\documentclass[11pt]{article}

\usepackage[final]{acl}
\usepackage{nert}
\usepackage{hyperref}
\usepackage{graphicx}
\usepackage{subcaption}

\usepackage{times}
\usepackage{latexsym}

\usepackage[T1]{fontenc}

\usepackage[utf8]{inputenc}

\usepackage{microtype}

\usepackage{inconsolata}

\usepackage{graphicx}
\usepackage{svg}
\usepackage{linguex}
\usepackage{tabularx}
\usepackage{dsfont}

\usepackage{booktabs}
\usepackage{xspace}
\usepackage[dvipsnames]{xcolor}
\usepackage{fvextra}

\definecolor{customred}{HTML}{9e2a2b}
\definecolor{customblue}{HTML}{2D43BF}
\definecolor{bright_red}{HTML}{bd5363}
\definecolor{bright_green}{HTML}{52c755}
\definecolor{yellow}{HTML}{b6b83d}
\definecolor{purple}{HTML}{b35fd4}
\definecolor{orange}{HTML}{6a8bd9}

\usepackage{amsthm}
\newtheorem{hypothesis}{Hypothesis}

\renewcommand{\nertcomment}[4]{\unskip}
\title{Slot-Filling Machines? Type frequency and distributional skewness\\ condition learning of abstract slots in English NPN constructions}

\author{Wesley Scivetti \quad Ethan Gotlieb Wilcox \quad Nathan Schneider \\
  Georgetown University \\
  \{\emldisplay{wss37@georgetown.edu}{wss37},
  \emldisplay{ethan.wilcox@georgetown.edu}{ethan.wilcox},
  \emldisplay{nathan.schneider@georgetown.edu}{nathan.schneider}\}\texttt{@georgetown.edu} \\
}

\begin{document}
\maketitle
\begin{abstract}

Slot-filling constructions, in which a fixed frame surrounds a variable slot or slots, are commonly found across the world's languages.
For example, in English \emph{Noun-Preposition-Noun (NPN)} constructions, two copies of a noun are connected by a preposition, e.g.,~\textit{day to day} or \emph{shoulder to shoulder}.
How do learners generalize about what lexical items can fill the slot?
We hypothesize that the productivity of the pattern that is learned will be sensitive to three key properties: the number of unique words that occur in the slot (\textit{type frequency}); whether the distribution of these words is Zipfian (\emph{skew}); and whether there is \textit{indirect evidence} of productivity from related constructions. 
Using English NPNs as a testbed, we create counterfactual pretraining corpora that vary along each of these dimensions, and test whether language models trained on these counterfactual corpora learn a productive pattern. 
Results provide evidence for effects of type frequency and distributional skewness, and a role for indirect evidence especially for less frequent NPNs.
Our study is the first to apply counterfactual pretraining to test preexisting hypotheses about productivity of slots in open-slot constructions.

\end{abstract}

\section{Introduction}
\newcommand{\mathcol}{Black}
\newcommand{\typefreq}[0]{\ensuremath{\textcolor{\mathcol}{\phi}}\xspace}

\newcommand{\zipfy}[0]{\ensuremath{\textcolor{\mathcol}{z}}\xspace}

\begin{figure}
    \centering
    \includegraphics[width=\columnwidth]{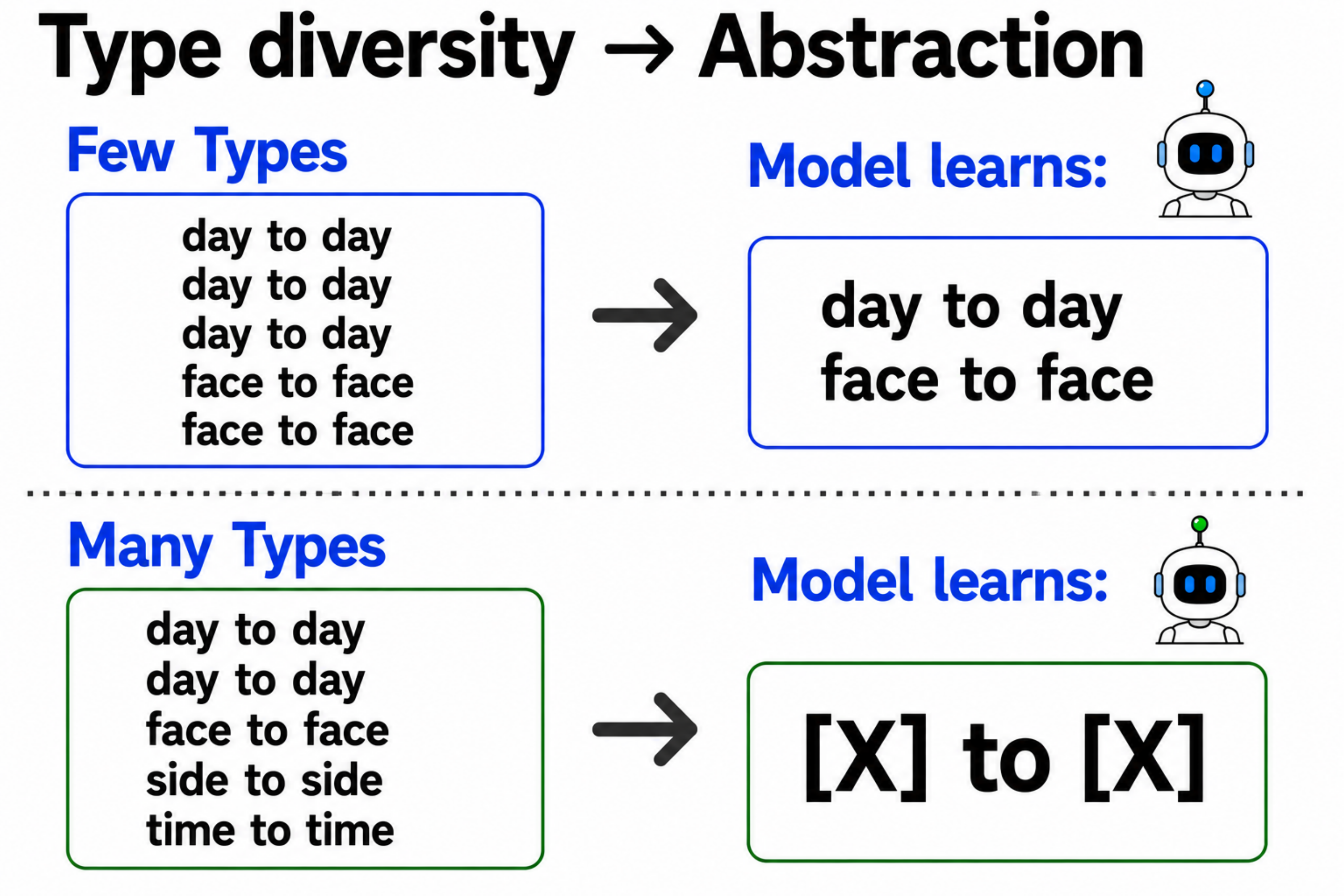}
    \caption{\textbf{Experiment 1 Summary:} Using counterfactual language modeling, we show that increased variability in pretraining facilitates generalization, while less variability boosts entrenchment.}
    \label{fig:page1_fig}
\end{figure}

During language learning, people acquire abstract generalizations from a finite amount of input.
Theories for how this process unfolds have stood at the core of cognitive science and linguistics for decades \citep{Chomsky_1965, Naigles_1990, Goldberg_1995, Pinker_Carey_Gleitman_Newport_Spelke_1989}.
Recently, LLMs have provided a new platform for testing and evaluating such theoretical proposals.
By treating LLMs as model learners \citep{warstadt2022artificial}, and intervening on the model's training data, it is possible to create counterfactual learning environments that explicitly test the relationship between input data and generalizations acquired by the model.
These methods can reveal learning trajectories in LMs, and can be used to generate hypotheses about statistical learning in people \citep{Misra_Kim_2026}.

Previous work in such counterfactual language modeling has revealed a complex interplay between data-driven learning \citep{oba-etal-2024-language,misra-mahowald-2024-language,Yao_Misra_Weissweiler_Mahowald_2025} and model inductive bias \citep{kallini-etal-2024-mission,yang-etal-2025-anything}.
Most studies have focused on how models learn what linguistic patterns are ungrammatical, either from direct \citep{oba-etal-2024-language,Yao_Misra_Weissweiler_Mahowald_2025} or indirect \citep{jumelet-etal-2021-language,misra-mahowald-2024-language,Yang_Bisazza_Schneider_Wilcox_2026} evidence.
However, equally important is how learners generalize about \emph{grammatical} patterns.
Once a pattern is learned as acceptable in some contexts, to which new lexical items can it be applied?
We study this question through the lens of \emph{slot-filler constructions}.
Some slot-filler constructions are highly productive, such as the idiom \emph{give X the slip}, where \emph{X} could be any animate noun phrase.
Others, such as \emph{blow one's X} are highly restrictive, admitting only a few fillers (e.g., \emph{top}, \emph{mind}).

While counterfactual generalization studies with LMs have been conducted investigating verbal alternations  \citep[e.g.,][]{Yao_Misra_Weissweiler_Mahowald_2025, Leong_Linzen_2026}, none have investigated how knowledge of observed grammatical patterns extends to unseen fillers within the slot-filler paradigm.

In this work, we ask: How does the distribution of slot-fillers in the training data impact LMs' expectations for novel fillers?
To answer this question, we look at \emph{Noun-Preposition-Noun} (NPN) constructions in English (e.g., \emph{day to day} or \emph{side by side}).
NPNs are a good testbed because they are moderately productive and combine with a wide variety of filler types. We construct pretraining datasets where the distribution of the repeated filler is drawn from a distribution that varies with respect to two parameters: (a) the skew of the distribution, ranging from Zipfian to uniform, and (b) the number of unique types that fill the slot.
We train a series of human-scale language models \citep{warstadtFindingsBabyLMChallenge2023} on these controlled datasets and measure their expectations for seen and novel fillers, testing what we term \emph{entrenchment} and \emph{generalization}, respectively.
We conduct a second suite of experiments investigating how the model's generalizations are governed by indirect evidence from related constructions, which in our case we consider to be NPNs with different prepositions.
Our main findings are:

\begin{enumerate}
    \item \textbf{Type frequency is crucial to generalization.} Generalization to unseen fillers increases as type frequency of seen fillers increases. On the other hand, entrenchment, which we define as expectation for fillers seen in training, is stronger when type frequency is low and exposure is concentrated around a few types.
    \item \textbf{Negative effect of Zipfian distributions.} Expectation for new fillers is stronger the less skewed the distribution of fillers in training.    
    \item \textbf{Indirect Evidence has uneven effect on different NPNs.} Less frequent NPNs (\textit{N upon N}, \textit{N by N}) benefit more from indirect evidence than higher frequency NPNs (\textit{N to N}, \textit{N after N}). Indirect evidence is particularly useful for learning the constraint on filler repetition, but is less useful for learning what contexts license particular fillers.
\end{enumerate}

\section{Background}\label{sec:background}

\subsection{Learning Abstractions}\label{sec:learning_abstractions}

Abstraction underlies productivity in many theories of language (\citealp{Chomsky_1965,Pinker_Carey_Gleitman_Newport_Spelke_1989,Gleitman_1990,Goldberg_1995}, cf.~\citealp{Ambridge_2020}).
One crucial consideration is how abstraction can be constrained:
Why are abstract, productive structures sometimes learned, but some knowledge remains lexically constrained and not fully productive? 
One factor that is thought to influence a pattern's productivity is its type frequency, or how many unique words are observed in the pattern \citep{Bybee_Slobin_1982,Rumelhart_McClelland_1987,Yang_2003,Goldberg_2006,Yang_2016}. Intuitively, if many unique lexical items are observed in a pattern or construction, that is a strong signal that the construction could plausibly be extended to unseen lexical items. 

In addition to type frequency, there is evidence that the skew of lexical items within a construction's input distribution is linked to generalization for humans. Many aspects of language are naturally Zipfian \citep{Zipf_1949,Piantadosi_2014,geurin_secondorder}, meaning that the most frequent unique types will account for an outsized proportion of the total observations. 
Experimental evidence shows that such distributions facilitate acquisition of novel lexical items and constructions in tightly controlled language learning studies \citep{Casenhiser_Goldberg_2005,Wolters_Lavi-Rotbain_Arnon_2024}, and recent computational evidence suggests that natural Zipfian distributions are helpful for learning subject-verb agreement in at least some data and modeling settings \citep{hobbs-mccoy-2026-collocational}. 

\subsection{Computational Modeling of Language Acquisition}

There is growing interesting in using neural language models to test theories related to how humans learn language. Much of this work attempts to improve the cognitive plausibility of language models, either by introducing cognitively-inspired architectural constraints \citep{mita-etal-2025-developmentally}, instilling helpful inductive biases via supplemental learning objectives \citep{hu-etal-2025-circuits,McCoy_Griffiths_2025}, or by training on ``human-scale'' pretraining data (e.g.~BabyLMs, \citealp{warstadtFindingsBabyLMChallenge2023}).

Beyond work towards cognitive plausibility, other work has tested how manipulations of pretraining data affect language model acquisition. Manipulations can target the properties of a language overall by creating impossible languages \citep{kallini-etal-2024-mission,yang-etal-2025-anything,ziv-etal-2026-biasless,janarthan-etal-2026-transformers}, or can narrowly target a set of target phenomena, in the paradigm of \emph{Filtered Corpus Training} \citep{patil-etal-2024-filtered}, or \emph{controlled rearing} \citep{misra-mahowald-2024-language}. This work has shown that indirect positive evidence from related structures and constructions can be a crucial learning signal for a range of linguistic phenomena (\citealp{jumelet-etal-2021-language,oba-etal-2024-language,misra-mahowald-2024-language,patil-etal-2024-filtered,scivetti-etal-2025-unpacking,Yang_Bisazza_Schneider_Wilcox_2026,dai-etal-2026-wheres}).

Our work falls into the line of research on Filtered Corpus Training and controlled rearing, though we adopt the term \textit{counterfactual language modeling} to emphasize that we are pretraining on altered, unnatural distributions to investigate their impact on learning. Our work is most similar in spirit to \citet{Yao_Misra_Weissweiler_Mahowald_2025}, who study the dative alternation, and \citet{Leong_Linzen_2026}, who study passivization. While both of these works manipulate pretraining data to produce counterfactual variants as we do, neither of these works focuses on slot-filler generalization specifically or on the relationship of training distributions to the extension of seen patterns to unseen lexical items.

\subsection{Noun-Preposition-Noun Constructions}

Noun-Preposition-Noun constructions (NPNs, \citealp{Jackendoff_2008}) are a family of constructions where two nouns or noun phrases are conjoined by a preposition. The NPN pattern can be seen in familiar English expressions like \textit{day to day} and \textit{shoulder to shoulder}, as well as in other languages \citep{ucxn,gorzoni-etal-2026-layer}. Where the pattern can generate novel types, the construction is said to be \textit{productive}: e.g., \pex{Conference-goers may scroll through the proceedings \textbf{paper by paper}}.

NPNs are often analyzed within the framework of Construction Grammar \citep{Goldberg_1995,Croft_2001}, which emphasizes the link between forms and meanings.
NPNs have somewhat idiosyncratic meanings that fall into distinct clusters, including iterative occurrence (\emph{day after day}), close contact (\emph{face to face}), or intensification (\emph{piles upon piles}). 
While the most common English NPN construction includes the preposition \emph{to}, productive NPNs exist with a range of prepositions, including \emph{after}, \emph{upon}, and \emph{by}. 
NPNs with different prepositions are thought to be distinct but related constructions \citep{Sommerer_Baumann_2021}. Still, different NPNs overlap considerably in terms of both the fillers they accept (e.g. \textit{day to day}, \textit{day by day}, \textit{day after day}) and their meanings. Thus, it is plausible that different NPNs may provide informative learning signals for each other.

NPNs have been the focus of some previous computational modeling studies \citep{rozner-etal-2025-constructions,rozner-etal-2025-babylms,scivetti-schneider-2025-construction,gorzoni-etal-2026-layer}, which have established that modestly-sized LMs (including BabyLMs) can learn the basic contingencies of the construction. Previous work has not, however, looked at NPNs as part of a counterfactual language modeling setup, as we do here.


\section{Modeling Framework}
\label{sec:modeling_framework}


\newcommand{\Cxn}[0]{\ensuremath{\textcolor{\mathcol}{\mathrm{\mathbf{X}}}}\xspace}
\newcommand{\cxn}[0]{\ensuremath{\textcolor{\mathcol}{\mathrm{\mathbf{x}}}}\xspace}

\newcommand{\FRAME}[0]{\ensuremath{\textcolor{\mathcol}{\mathcal{F}}}\xspace}
\newcommand{\Frame}[0]{\ensuremath{\textcolor{\mathcol}{\mathrm{\mathbf{F}}}}\xspace}
\renewcommand{\frame}[0]{\ensuremath{\textcolor{\mathcol}{\mathrm{\mathbf{f}}}}\xspace}

\newcommand{\FILLER}[0]{\ensuremath{\textcolor{\mathcol}{\mathcal{Y}}}\xspace}
\newcommand{\Filler}[0]{\ensuremath{\textcolor{\mathcol}{\mathrm{\mathbf{Y}}}}\xspace}
\newcommand{\filler}[0]{\ensuremath{\textcolor{\mathcol}{\mathrm{\mathbf{y}}}}\xspace}
\newcommand{\fillertok}[0]{\ensuremath{\textcolor{\mathcol}{y}}\xspace}

\newcommand{\alphabet}[0]{\ensuremath{\textcolor{\mathcol}{\Sigma}}\xspace}
\newcommand{\slotsymbol}[0]{\ensuremath{\textcolor{\mathcol}{\texttt{[s]}}}\xspace}
\newcommand{\fullalphabet}[0]{\ensuremath{\textcolor{\mathcol}{\overline{\Sigma}}}\xspace}

\newcommand{\Observed}[0]{\ensuremath{\textcolor{\mathcol}{\mathrm{O_{\cxn}}}}\xspace}

\newcommand{\prior}[0]{\ensuremath{\textcolor{\mathcol}{\varepsilon}}\xspace}

\newcommand{\model}[0]{\ensuremath{\textcolor{\mathcol}{\theta}}\xspace}

\newcommand{\Training}[0]{\ensuremath{\textcolor{\mathcol}{\mathcal{T}}}\xspace}

\newcommand{\framestartidx}[0]{\ensuremath{\textcolor{\mathcol}{f_1}}\xspace}
\newcommand{\framerestartidx}[0]{\ensuremath{\textcolor{\mathcol}{f_2}}\xspace}
\newcommand{\filleridx}[0]{\ensuremath{\textcolor{\mathcol}{y}}\xspace}
\newcommand{\contextrestartidx}[0]{\ensuremath{\textcolor{\mathcol}{c_1}}\xspace}

\newcommand{\word}[0]{\ensuremath{\textcolor{\mathcol}{w}}\xspace}
\newcommand{\words}[0]{\ensuremath{\textcolor{\mathcol}{\mathbf{w}}}\xspace}

\newcommand{\Context}[0]{\ensuremath{\textcolor{\mathcol}{\mathrm{\mathbf{C}}}}\xspace}
\newcommand{\context}[0]{\ensuremath{\textcolor{\mathcol}{\mathrm{\mathbf{c}}}}\xspace}

\newcommand{\lm}[0]{\ensuremath{\textcolor{\mathcol}{LM}}\xspace}
\newcommand{\params}[0]{\ensuremath{\textcolor{\mathcol}{\mathbf{\theta}}}\xspace}
\newcommand{\data}[0]{\ensuremath{\textcolor{\mathcol}{\mathcal{D}}}\xspace}
\newcommand{\aff}[0]{\ensuremath{\textcolor{\mathcol}{\text{JointFiller}}}\xspace}

\subsection{Constructions as Frame-Filler Tuples}

Let \alphabet denote a set of symbols and $\alphabet^*$ the Kleene closure of symbol strings.
The variable $\word \in \alphabet$ denotes a word and $\words \in \alphabet^*$ denotes a sequence of words, i.e., a string.
We are interested in modeling slot-filling constructions, which have three parts: a frame, a filler, and a surrounding context.
Consider the sentence \emph{After leaving the opera, she gave him the slip}, where \emph{him} is the filler, \emph{gave $\dots$ the slip} is the frame, and \emph{after leaving the opera,} is the surrounding context.\footnote{For the purposes of our study, frames are single-word prepositions, i.e., \emph{to} in \emph{day to day}.}
For a given sequence $\words = [\word_1 \dots \word_N]$, 
we partition the sequence into three non-overlapping sets of tokens: \filler for the fillers, \frame for the frame, and \context for the surrounding context.
We denote the random variables that range over these fillers, frames, and contexts as \Filler, \Frame, \Context, respectively.


\subsection{Modeling the Distribution of Fillers}

We model the distribution of fillers for a given construction as being governed by the probability function $P_{\typefreq,\zipfy}(\cdot)$, whose support is $[\filler^{1}, \cdots, \filler^{\typefreq} ]$, i.e., an ordered vector of \typefreq possible fillers.
We use a generalized Zipfian distribution over \typefreq elements:
\begin{align} \label{eq:filler_dist}
    P_{\typefreq,\zipfy}(\Filler = \filler^i \mid \Frame = \frame)
= \frac{i^{-\zipfy}}{\sum_{j=1}^{\typefreq} j^{-\zipfy}},
\end{align}
where $i$ is the frequency rank of the combined slot fillers $\filler^i$, and \zipfy controls the skew of the distribution. 
For NPN, the fillers of the two noun slots are identical, so this is simply a ranking of nouns by their frequency in the construction for a given sample.

We use \cref{eq:filler_dist} to characterize the distribution of fillers in language data.
Let $\FILLER_{\frame}(\data)$ be the fillers observed with instances of frame \frame across a dataset \data.
We construct training datasets for different parameter settings of \typefreq and \zipfy such that the distribution of fillers are sampled from
$P_{\typefreq,\zipfy}(\cdot)$.

\subsection{Language Models \& Metrics of Constructional Knowledge}

\newcommand{\test}[0]{\ensuremath{\textcolor{\mathcol}{\mathcal{T}}}\xspace}
\newcommand{\paramlm}[0]{\ensuremath{\textcolor{\mathcol}{\lm_{\typefreq,\zipfy}}}\xspace}
\newcommand{\paramlmind}[0]{\ensuremath{\textcolor{\mathcol}{\lm_{\data_{\filler^\prime, \cxn^\prime}}}\xspace}}

A language model, \lm, is a function that provides probability distributions over words given a context. In our experiments, we work with masked language models, and so we take context to be bidirectional.
That is, a language model provides the distribution $P(\word_i \mid \words_{\neg i})$.


We are interested in understanding the preferences that a language model has for slot fillers, given a frame and a surrounding context.
First, we consider the overall probability assigned to the pair of fillers in context. We quantify this for each test set NPN instance as:
\begin{align}
    \aff(\langle \filler, \frame, \context\rangle) = \log P(\filler \mid \frame,\context)\label{eq:affinity1} 
\end{align}
i.e., the log probability that the model assigns to the filler tokens of $\filler$, given the frame and surrounding context. For NPNs, there are two slots, and in our experiments each filler consists of a single token.
We compute their joint probability via the chain rule:
\begin{align}
P(\filler \mid \frame, \context) = P(\fillertok_1 \mid \frame, \context) \times P(\fillertok_2 \mid \fillertok_1, \frame, \context)
\end{align}
where $P(\fillertok_1 \mid \frame, \context)$ is approximated by masking the token for the second filler ($y_2$).


Second, we are interested in the influence that fillers of different slots have on each other. We measure the probability of each filler if the other slots' fillers are known: for the $i$th slot ($i \in \{1, 2\}$ for NPN),
\newcommand{\globaff}[0]{\ensuremath{\textcolor{\mathcol}{\text{CondFiller}}}\xspace}
\begin{equation}\label{eq:global_aff}
    \globaff_i(\langle \filler, \frame, \context\rangle) = P(\filler_i \mid \frame, \context, \filler_{\neg i})
\end{equation}
$\globaff$ is a special case of \citeposs{rozner-etal-2025-constructions} \emph{global affinity} metric, which records the probability of a masked target word given all other (unmasked) words.

\subsection{Effect of \zipfy and \typefreq}

In our experiments, we are particularly interested in exploring the relationship between \zipfy, \typefreq, and knowledge of NPNs.
To get a more granular sense of what a given LM has learned, we use our metrics to evaluate two key properties of constructional knowledge: entrenchment and generalization.

\newcommand{\entaff}[0]{\ensuremath{\textcolor{\mathcol}{\texttt{Aff}_{\texttt{entrenchment}}}}\xspace}
\newcommand{\genaff}[0]{\ensuremath{\textcolor{\mathcol}{\texttt{Aff}_{\texttt{generalization}}}}\xspace}
\newcommand{\testent}[0]{\ensuremath{\textcolor{\mathcol}{\mathrm{T_{\texttt{entrenchment}}}}}\xspace}
\newcommand{\testgen}[0]{\ensuremath{\textcolor{\mathcol}{\mathrm{T_{{\texttt{generalization}}}}}}\xspace}
\newcommand{\dataent}[0]{\ensuremath{\textcolor{\mathcol}{\mathcal{T_{\texttt{ent}}}}}\xspace}
\newcommand{\datagen}[0]{\ensuremath{\textcolor{\mathcol}{\mathcal{T_{\texttt{gen}}}}}\xspace}

\newcommand{\dataindirect}[0]{\ensuremath{\textcolor{\mathcol}{\data_{\filler^\prime, \cxn^\prime}}}\xspace}

\paragraph{Entrenchment.}
Entrenchment is the hypothesis that learners will come to expect the forms they encounter repeatedly \citep{Braine_Brooks_1995}.
Entrenchment says that the more a model observes \textit{day to day} and \textit{face to face} in its training, the more it should devote probability mass toward generating those expressions in new contexts.
To measure entrenchment, we calculate \aff and \globaff using a test set $\test_{\texttt{seen}}$, where $\forall \fillertok \in \FILLER_{\frame}(\test_{\texttt{seen}}) : \fillertok \in \FILLER_{\frame}(\data) $.\footnote{We also calculate a slot accuracy metric, which is similar to \globaff. See Appendices \ref{sec:app_accuracy}, \ref{sec:exp1_details}, and \ref{sec:app_exp2_details}.}
That is, all slot filler noun types in our test data are also observed as NPN fillers in the training data \data.

\paragraph{Generalization.}
To measure generalization of fillers beyond those seen in training, we calculate \aff and \globaff using a test set $\test_{\texttt{unseen}}$, where $\forall \fillertok \in \FILLER_{\frame}(\test_{\texttt{unseen}}) : \fillertok \notin \FILLER_{\frame}(\data) $.




\subsection{Evidence from Related Constructions}

\newcommand{\target}[0]{\ensuremath{\textcolor{\mathcol}{\mathrm{\mathbf{x_{\texttt{target}}}}}}\xspace}

We test whether NPNs with different prepositions (e.g. \emph{N to N} vs.~\emph{N upon N}) provide learning signals for one another. We consider such evidence to be \textit{indirect evidence}, under the assumption NPNs with different prepositions are different constructions. In our notation, the preposition of an NPN constitutes the constructional frame \frame.

For a given \frame, to test learning via indirect evidence from related constructions, we consider NPN instances in the training data bearing frames other than \frame: $\data_{\neg \frame}$.\footnote{In all conditions, only a small fraction of the training sentences have an NPN (at most 6749 of $\approx$13M total sentences in BabyLM strict).}
For example, if our target is the \emph{N to N} construction, we construct a training dataset that omits \emph{N to N} instances but includes other NPNs, such as \emph{N upon N} and \emph{N after N}.
This simulates learning with only indirect evidence. We can also create datasets where both direct and indirect evidence is included during training (i.e., both the target NPN and other related NPNs are included).  

\paragraph{Entrenchment.}

Let $\test_{\frame}$ be an evaluation set of sentences with NPNs whose frame (preposition) is \frame.
We test whether including indirect evidence alongside direct evidence improves performance on $\test_{\frame}$. This comparison pits a model trained only on $\data_{\frame}$ (only direct evidence) against a model trained on the full range of NPNs. In both cases, we ensure the model's training data has full coverage of the NPN expressions in $\test_{\frame}$.

\paragraph{Generalization.}

We test generalization by comparing performance on $\test_{\frame}$ for two kinds of models: models that do not observe the NPN frame \frame, but see other NPNs (purely indirect evidence); and models that see no NPNs of any kind. Because the target NPN is unseen by both models, this comparison tests the extent to which indirect evidence can facilitate generalization to unseen constructions (as in past work, e.g.~\citealp{misra-mahowald-2024-language}).


\subsection{Predictions}

Inspired by both generativist and constructivist accounts of learning in which type frequency facilitates productivity \citep{tomaselloConstructingLanguageUsageBased2005b,Yang_2016,Goldberg_2019}, we hypothesize: 
\begin{hypothesis}
    Larger values of \typefreq will lead to higher values of $\aff$ and $\globaff$ on $\test_{\texttt{unseen}}$ (higher generalization). 
\end{hypothesis}

Based on experimental psycholinguistic evidence of the benefits of Zipfian distributions \citep{Casenhiser_Goldberg_2005,Wolters_Lavi-Rotbain_Arnon_2024}, we hypothesize: 
\begin{hypothesis}
    Increasing \zipfy will lead to higher entrenchment and generalization scores.
\end{hypothesis}

Following past counterfactual language modeling results (\citealp{misra-mahowald-2024-language, Yao_Misra_Weissweiler_Mahowald_2025}, inter alia), we hypothesize:

\begin{hypothesis}
Entrenchment and Generalization will be reduced in the absence of direct evidence.
\end{hypothesis}

\section{Methods}

\subsection{Dataset Creation}

To create our counterfactual corpora for training, we use DECAF \citep{muller-eberstein-etal-2025-decaf} to obtain Universal Dependencies \citep{de-marneffe-etal-2021-universal} parses for the BabyLM training set. In Experiment 1, we take the natural training set and downsample the NPN sentences or add new ones as necessary to meet the desired frequency criteria.\nss{just NtoN?} Augmentation utilizes sentences with NPNs generated by GPT-5.4 \citep{openai_gpt54_2026}.
We manually verify a subset of generated data to ensure that the generated NPNs are grammatical, with a human and an LLM judge demonstrating high agreement, and both finding that generated NPNs are generally of high quality (Mean Absolute Error of .31 pts on a 5 point Likert scale, average acceptability of 4.73/5). See Appendix \ref{sec:acceptability_analysis} for details on the generation procedure and manual evaluation. To control for indirect evidence, all NPN exemplars in Experiment 1 are limited to \textit{N to N}. All models in Experiment~1 are exposed to an identical total number of tokens of \textit{N to N}. 


For Experiment 2, we combine filters of target prepositions with filters of other related NPNs. In this experiment, we expand the experiment to 4 common English NPNs: \emph{N to N}, \emph{N after N}, \emph{N upon N}, and \emph{N by N}. To control for the total number of data points in these conditions, we introduce a control setting where we remove an equivalent number of randomly-chosen sentences. This comes to 6,749 random sentences filtered out. 

\begin{figure*}[ht] 
  \begin{subfigure}[b]{0.5\textwidth}
    \centering 
    \textbf{(a)}
    \includegraphics[width=0.95\textwidth]{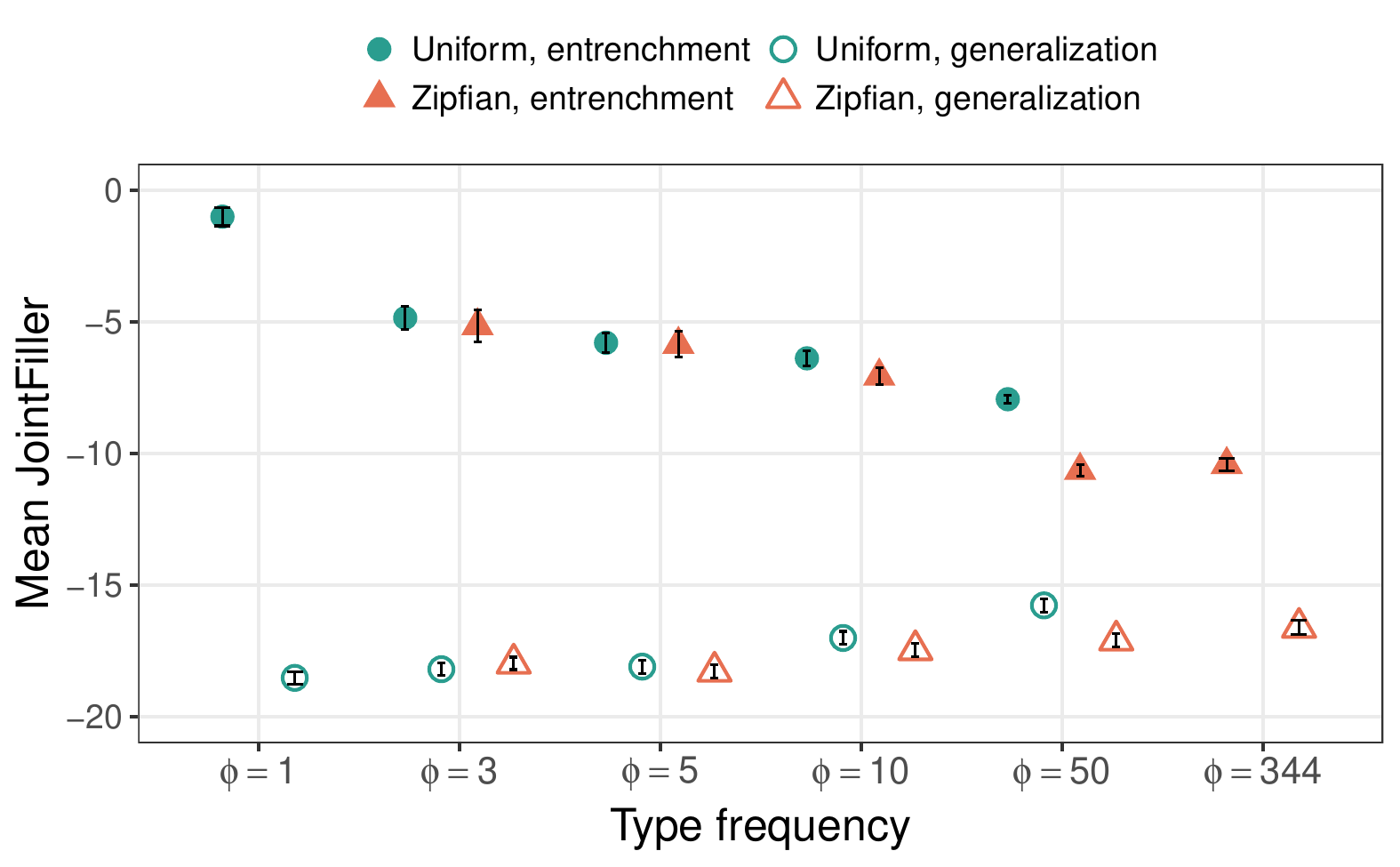}
        \label{fig:exp1a}
  \end{subfigure}
  \begin{subfigure}[b]{0.5\textwidth}
    \centering 
    \textbf{(b)}
    \includegraphics[width=0.95\textwidth]{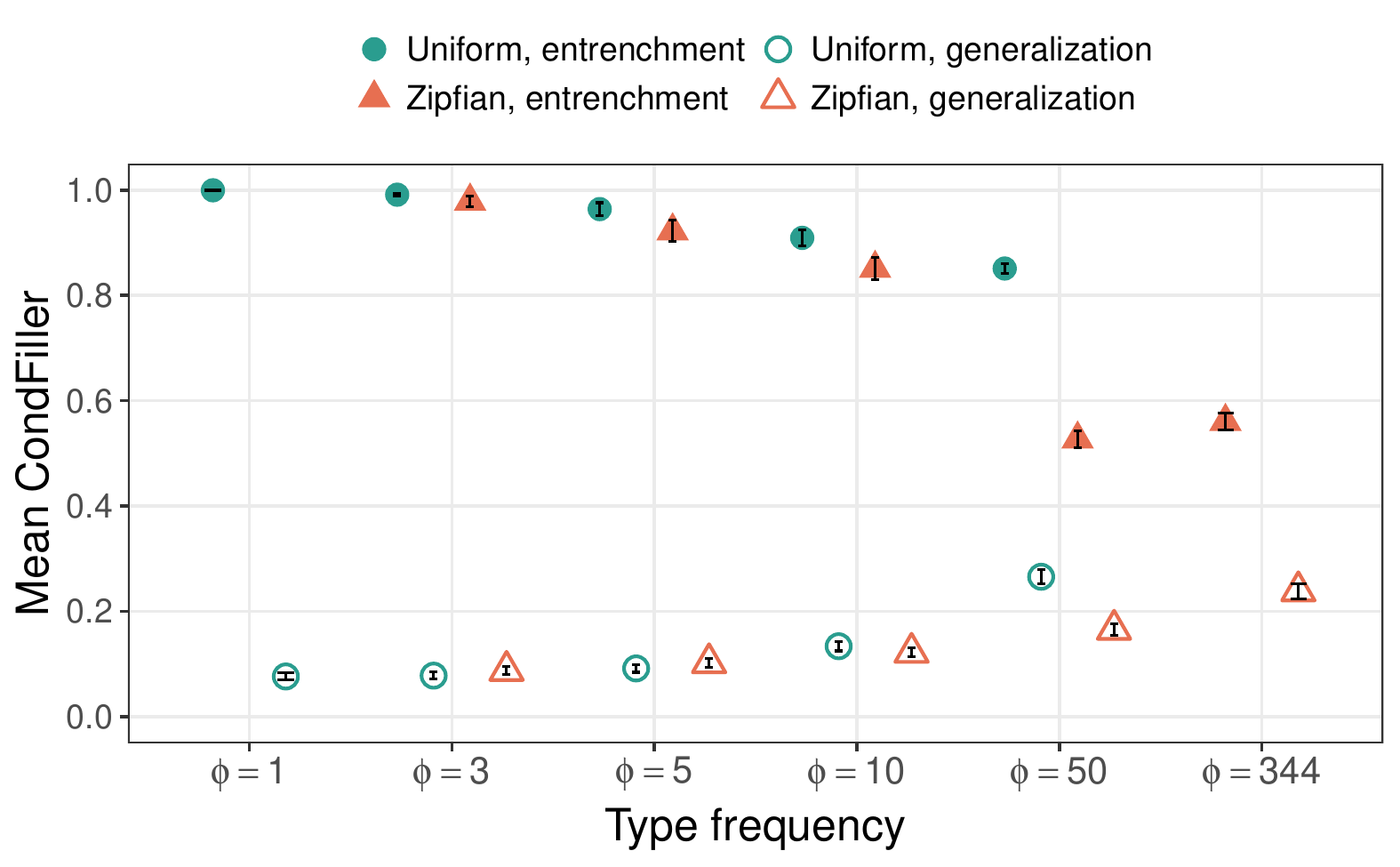}
        \label{fig:exp1b}
  \end{subfigure}
  \vspace{-0.5cm}
  \caption{\textbf{Experiment 1 Results: Entrenchment and generalization of \emph{N to N} as a function of the training distribution.} The x-axis shows the number \typefreq of NPN types seen in pretraining, and the y-axis is \aff in panel \textbf{(a)} and \globaff in \textbf{(b)}. Means are shown with error bars reflecting 95\% confidence intervals. Entrenchment  (measured on types seen in pretraining) decreases as \typefreq increases, especially on the \aff metric. In contrast, generalization (measured on instances of types \emph{not} seen in pretraining) rises significantly with increasing \typefreq, though it remains well below entrenchment scores. 
  For both entrenchment and generalization, uniformity starts to confer an advantage over Zipfianness as type frequency increases.}
  \label{fig:exp1_gen_aff}
\end{figure*}

\subsection{Training}

We train GPT-BERT models \citep{charpentier-samuel-2024-bert}.
This architecture was the winning submission from the BabyLM challenge \citep{hu-etal-2024-findings}, meaning it performs well at smaller data scales. The GPT-BERT architecture jointly optimizes Masked-Language-Modeling (MLM) and autoregressive language modeling objectives. We train our models for an equal number of MLM and autoregressive epochs. All models are trained on 20 epochs of the BabyLM strict (100M tokens) train dataset, with manipulated evidence of NPNs where appropriate. All results are averaged across three random seeds per condition. Hyperparameters and other training details are included in Appendix \ref{sec:app_training_hyper}.

\subsection{Evaluation}

We evaluate \aff and \globaff, defined in  \cref{eq:affinity1,eq:global_aff} respectively, in each counterfactual scenario. We follow \citet{rozner-etal-2025-babylms} in evaluating BabyLMs on NPN constructions for which the noun fillers are tokenized as single tokens. 

\section{Experiment 1: Impact of \typefreq and \zipfy}
\label{sec:exp1_main}

\paragraph{Training.} For this experiment, we create datasets \data for a range of values of \typefreq and \zipfy, specifically: $\typefreq = \{1,3,5,10,50\}$, and $\zipfy = \{0,1.18\}$, where $z=0$ is a fully uniform distribution and $z=1.18$ corresponds to the skewness of the natural distribution for NPNs with \textit{to}, as estimated using maximum likelihood estimation on the BabyLM strict training set. As a comparison point, we also train a model with the natural distribution $\data_{\texttt{natural}}$: $\typefreq = 344$, $z=1.18$.



\paragraph{Evaluation.}

As stated in \cref{sec:modeling_framework}, we create two evaluation datasets: $\test_{\texttt{seen}}$ to test entrenchment of seen NPNs, and $\test_{\texttt{unseen}}$, which tests generalization to unseen nouns. We constructed each dataset to include 2,000 total examples spread across 50 unique noun types with different surrounding contexts. Following \citet{rozner-etal-2025-babylms}, we construct these datasets synthetically using GPT-5.4 \citep{openai_gpt54_2026}. We ensure that unseen noun types are grammatical by gathering natural examples from COCA \citep{Davies_2010} of NPNs with nouns not observed in the BabyLM training. We then use these as seed examples for generating $\test_{\texttt{unseen}}$. For all settings of \typefreq and \zipfy, we evaluate \aff and \globaff for both evaluation datasets (see \cref{sec:modeling_framework}). 


\subsection{Results}

\paragraph{Entrenchment.} Entrenchment results are shown in Figure \ref{fig:exp1_gen_aff}. We see an inverse trend between \typefreq and \aff on our entrenchment evaluation set. Because all models are trained with an equal total number of NPNs, higher values of \typefreq mean that observations are more spread out across many exemplars, while lower values of \typefreq mean that the model has observed some nouns many more times within the construction. Thus, entrenchment is closely tied to the frequency of observation in pretraining. \globaff remains relatively high even as type frequency increases. This indicates that a smaller number of seen instances are needed to grasp the repetition constraint which underlies the relationship between fillers. In most cases, a lower \zipfy value (i.e., more uniform distribution) leads to higher entrenchment, though the effect is most pronounced at $\typefreq=50$. 

\paragraph{Generalization.}
Generalization results are also shown in Figure \ref{fig:exp1_gen_aff}. All models assign much lower probabilities to generalization exemplars relative to observed NPNs. Still, we observe differences between our training scenarios in terms of generalization. We observe a trend where increasing \typefreq increases generalization to unseen types across both our metrics. Generalization is lowest when $\typefreq = 1$, and jumps in between $\typefreq=5$ and $\typefreq=10$, as well as between $\typefreq=10$ and $\typefreq=50$. Interestingly, at $\typefreq=50$ the uniform distribution outperforms the Zipfian one to achieve the highest generalization out of all settings. This result contrasts with the human experimental literature which has found Zipfian distributions to be helpful on a range of learning tasks \citep[e.g.,][]{Casenhiser_Goldberg_2005}.

\noindent\textbf{Significance Testing.}
We run linear mixed effects models using the \texttt{lme4} and \texttt{lmerTest} packages in \texttt{R}, with \typefreq and \zipfy, and their interaction as fixed effects and $\typefreq=3$ and $\zipfy=0$ as our base conditions. We predict the item-level scores for each of our metrics, and include random effects for individual items and for individual models (which differ by random seed and condition). For entrenchment, we observe significant main effects for $\typefreq=5$, $\typefreq=10$, and $\typefreq=50$ ($p<.001$) for \aff, but do not observe significant main effects for \globaff. This indicates that direct experience is particularly useful for determining the contexts in which particular fillers are appropriate, while recognizing the repetition constraint is learnable from less data. For both \globaff and \aff, we find a significant negative interaction between Zipfian skew and both $\typefreq=10$ ($p<.05$), and $\typefreq=50$ ($p<.001$).

Regarding generalization, we find that both \globaff and \aff have a significant main effect for $\typefreq=10$ and $\typefreq=50$ ($p<.001$), and there is a significant negative interaction between $\typefreq=50$ and Zipfian skew ($p<.001$). We find a negative interaction between Zipfian skew and $\typefreq=10$ ($p<.05$) for \aff, but not \globaff. See \cref{sec:app_exp1_sig} in Appendix~\ref{sec:exp1_details} for full LME results.

\begin{figure*}
    \centering\includegraphics[width=.97\textwidth]{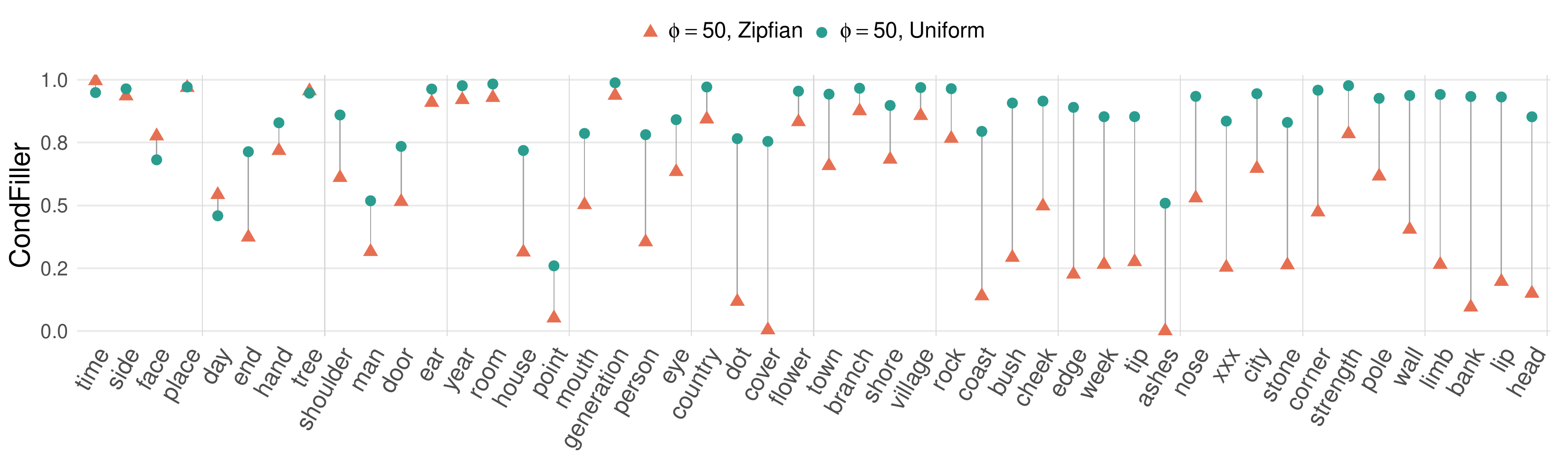}
    \caption{\textbf{\globaff scores for individual seen fillers (entrenchment) in Experiment 1.} Fillers appear in descending order by frequency in $\data_{\texttt{natural}}$.}
    \label{fig:exp1_ent_sim}
\end{figure*}

\subsection{Analysis}

We find that with a sufficiently high \typefreq value, uniform distributions lead to better learning outcomes than Zipfian ones for both entrenchment and generalization. Because this finding contrasts with our expectations from human experimental research, we conduct further analysis on the difference in performance between $\typefreq=50,\zipfy=0$ and $\typefreq=50, \zipfy=1.18$. 

\noindent\textbf{Entrenchment.}
Because $\zipfy=0$ sees more examples of low frequency types, higher entrenchment scores may reflect higher entrenchment of fillers that are infrequently seen in the Zipfian distribution, as opposed to higher performance across the board. \Cref{fig:exp1_ent_sim} confirms that this frequency effect substantially impacts performance, with larger gaps in performance on seen types that occur with low frequency in the Zipfian data, though there is substantial filler-to-filler variation.

\begin{figure*}
    \centering\includegraphics[width=.97\textwidth]{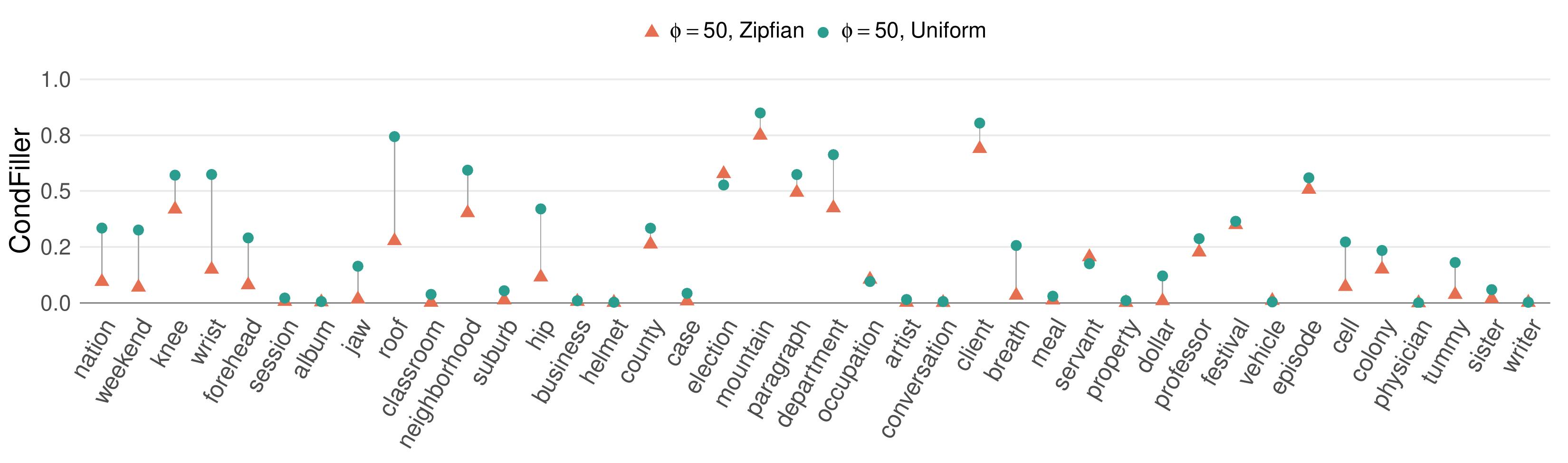}
    \caption{\textbf{\globaff scores for individual unseen fillers (generalization) from Experiment 1.} Fillers are shown in descending order by maximum lexical similarity to seen fillers. We do not find any noticeable effect of similarity to seen fillers on generalization differences between conditions.}
    \label{fig:exp1_gen_sim}
\end{figure*}

\noindent\textbf{Generalization.}
The performance gap on generalization is more mysterious. We find that $\typefreq=50$, $\zipfy=0$ consistently outperforms $\typefreq=50$, $\zipfy=1.18$ across most fillers in the generalization test set. We investigate two potential hypotheses underlying this difference: performance gap is most pronounced on nouns that are highly similar to seen filler, and that the perofrmance gap is highest on nouns most frequent in the BabyLM training data. Figure \ref{fig:exp1_gen_sim} shows that similarity to seen fillers does not underlie the difference between conditions. We further find that the overall lexical frequency of unseen fillers in the training corpus is not clearly related to the performance between the two conditions. See Appendix \ref{sec:exp1_details} for details.  

\subsection{Discussion}

We find that type frequency is a major driver of how strongly LMs generalize to unseen fillers. We observe jumps in performance between 5 unique types and 10 unique types, and again between 10 and 50 unique types. This finding aligns well with theories of acquisition which posit a central role of type frequency in generalization. 

We find that Zipfian distributions are less conducive to generalization than uniform distributions, and the effect is more pronounced as \typefreq increases. This finding is surprising given the experimental evidence supporting the usefulness of Zipfian distributions for learning other constructional phenomena \citep{Casenhiser_Goldberg_2005}. However, we note that learning \emph{whether} something is a construction may be different than learning how the construction can be productively used. It is possible that Zipfian distributions are particularly helpful in earlier stages of learning, when recognizing a constructional pattern is still challenging. In our setting, all models are trained with the same \emph{token} frequency of exemplars, equivalent to the natural number of NPNs with \textit{to} in our corpus. It is possible that Zipfian distributions would be more helpful with fewer  exemplars or may facilitate quicker generalization. We leave a potential learning dynamics analysis as well as different sampling conditions for future work.

\section{Experiment 2: Learning from Indirect Evidence}
\label{sec:exp2_main}

For this experiment, we compare models that are exposed only to indirect evidence from related NPN constructions (\emph{No Prep} in \cref{fig:exp2_main_aff}), to those exposed to no evidence of NPNs whatsoever (\emph{None} in  \cref{fig:exp2_main_aff}). We also compare conditions where a model has seen a full, natural distribution of the target NPNs with no indirect evidence (\emph{Only Prep} in  \cref{fig:exp2_main_aff}), to a random filtering baseline with direct and indirect evidence (\emph{Random} in \cref{fig:exp2_main_aff}). See \cref{tab:exp2_counts} in Appendix~\ref{sec:app_exp2_details} for total filtering counts.


\subsection{Results}

\begin{figure*}
    \centering
    \includegraphics[width=.9\textwidth]{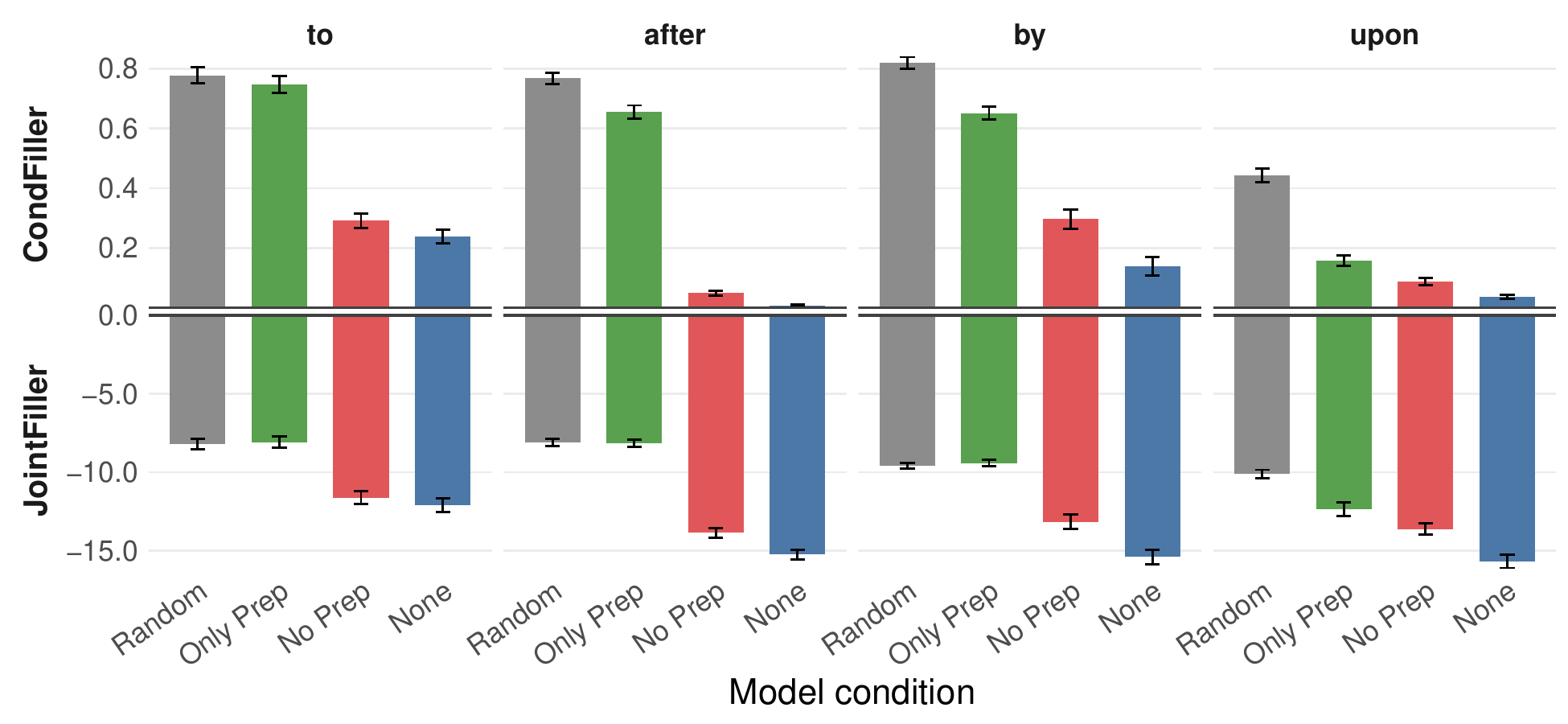}
    \caption{\textbf{\globaff and \aff across NPN constructions in Experiment 2.} Averages are presented for 4~target constructions: N\textit{after}N, N\textit{by}N, N\textit{to}N, and N\textit{upon}N. Training condition labels indicate which NPN instances are retained after filtering---``None'': no NPNs seen in training; ``No Prep'': only NPNs with prepositions different from the target are seen (No Preps of the target NPN are seen); ``Only Prep'': only NPNs with the same preposition as the target are retained; ``Random'': random filtering control with full range of NPN instances. Error bars reflect 95\% confidence intervals over the mean value across all examples in the dataset.}
    \label{fig:exp2_main_aff}
\end{figure*}

Results for all indirect evidence experiments are shown in  \cref{fig:exp2_main_aff}. We see that several broad trends emerge, though each preposition behaves slightly differently. Regarding both metrics: All prepositions perform substantially better when they receive direct evidence (\textit{Random} and \textit{Only Prep}) compared to when they do not (\textit{No Prep} and \textit{None}). Regarding the \globaff metric, we see that in all cases \textit{Random} outperforms \textit{Only Prep}, indicating that indirect evidence from related NPNs is beneficial. Interestingly, the magnitude of the effect increases for the less frequent NPNs (\textit{N by N}, \textit{N upon N}), whereas the effect is smaller for \textit{N after N} and very small for the most common NPN, \textit{N to N}. 

There are other notable differences between NPNs with different prepositions. We in particular highlight that the repetition constraint on \textit{N to N} is learned at least somewhat without any evidence of NPNs (as shown by a \globaff of $\approx$.25 in the \textit{None} setting).\nss{maybe models are generally inclined to assign high probability to repeating nouns absent a good semantic cue? in general there's a lot of repeated words in CHILDES utterances} It is not immediately clear why this NPN is learnable via alternative evidence as opposed to others. On the other hand, \textit{N upon N} is not particularly well learned in any setting. This is likely due to its low frequency: even the full model only sees 133 instances of \textit{N upon N}, over 7 times less than the next least frequent NPN that we test, \textit{N by N}. Regarding \aff, we find that differences between the \textit{Random} and \textit{Only Prep} conditions are lessened or even reversed in direction (for \textit{to} and \textit{by}).

\paragraph{Significance Testing.} Trends are tested statistically with paired $t$-tests between the relevant conditions. In particular, we focus on comparisons between the Random and Only Prep conditions, and No Prep and None conditions. 

We find significant differences ($p<0.001$) between almost all conditions for \globaff, while most differences between \textit{Random} and \textit{Only Prep} are insignificant or significant in the reverse direction for \aff. See Appendix~\ref{sec:app_exp2_details} for detailed $t$-test results.

\subsection{Discussion}

The fact that less frequent NPNs benefit more from indirect evidence echoes past findings using controlled rearing \citep{misra-mahowald-2024-language} and also findings using causal interpretability methods, which have shown that less frequent constructions share causal mechanisms with more frequent ones \citep{boguraev-etal-2025-causal,desai-nair-2026-filling,kryvosheieva-etal-2026-different,kumon-yanaka-2026-fine}. The asymmetric relationship between NPNs of different frequencies aligns with this mechanistic explanation: large amounts of indirect evidence may lead to a robust mechanism that a less frequent NPN can at least partially tap into. 

We note consistent positive differences between \textit{Random} and \textit{Only Prep} conditions for \globaff, but this effect is dramatically diminished when measured using the \aff metric. We hypothesize that this is due to differences in how indirect evidence relates to the relationship of appropriate fillers to context. While indirect evidence helps learn the NPN-internal constraint regarding repeated slot-fillers, direct evidence of a construction is more beneficial for learning the contexts in which a particular filler is licensed, which is crucial for \aff. This finding also illustrates a broader point: the internal constraints on constructional slots may be learned via different evidence than learning how context affects the choice of the appropriate filler.


\section{Conclusion}

In this work, we used counterfactual training of human-scale language models to test hypotheses about statistical learning of slot-filling in NPN constructions.

\textbf{Experiment~1} tested how type frequency and distributional skew impact a model's entrenchment and generalization for NPN constructions, finding:

(i)~Type frequency has a differential effect on generalization and entrenchment.
For generalization, we find that type frequency is facilitative, aligning with theoretical and experimental claims about its central role in learning generalizations \cite{Goldberg_2006,Yang_2016,Schuler_Yang_Newport_2016}.
For entrenchment, we find the opposite: increasing type frequency decreases entrenchment of seen types (\cref{sec:exp1_main}), meaning that the number of times a filler is observed (unsurprisingly) directly impacts its entrenchment. 

(ii)~Regarding skew, we find that uniform distributions lead to more generalization than Zipfian distributions. This finding is somewhat unexpected, given past research in experimental psycholinguistics \citep{Casenhiser_Goldberg_2005,Wolters_Lavi-Rotbain_Arnon_2024} and recent computational evidence \citep{hobbs-mccoy-2026-collocational}. One potential hypothesis is that the rarity of NPNs in natural data affects how useful a Zipfian distribution is. For humans, it's likely that NPNs are acquired relatively late and in a context where complex grammatical and lexical knowledge of English has already solidified. We note that in this work we only manipulate NPNs, so the rest of the pretraining data maintains its natural Zipfian distributional properties, which may facilitate learning in some way. Another possibility is that Zipfian distributions are helpful in speeding acquisition given limited input, and that a uniform distribution becomes more informative with more examples. Since we keep the absolute frequency of NPNs constant in Experiment 1, our results cannot speak to this possibility. Future work investigating the effect of different distributions in cases where the construction's absolute frequency is manipulated could inform this hypothesis. 


\textbf{Experiment 2} tested the importance of indirect evidence for learning NPNs. Results show that indirect evidence is useful to some degree, though the effect of direct evidence dominates. Indirect evidence is particularly useful for less frequent NPNs, pointing to the possibility of shared representations, though we leave a mechanistic account of NPN acquisition to future work. 

Overall, our results shed light on how input distributions relate to the productivity of slot-filler constructions like NPNs. We hope that our methodology inspires more investigation into how specific properties of evidence in pretraining data affect model downstream performance, particularly on unseen items. 


\section*{Limitations}

Our study focuses on the English NPN family and the GPT-BERT architecture at the BabyLM scale. Whether the results generalize to other constructions, languages, architectures, and training scenarios is an open question. While NPNs unique property of having a repeated filler allows us to disentangle contextual effects from construction-specific pressures, this idiosyncrasy may limit the generalization of these findings to other constructions.
Experiment~1 only tests the N\textit{to}N construction. We choose this construction because it is the most common and varied NPN in English, and this allows us to construct a range of counterfactual language modeling scenarios that still do not have the full type frequency of the natural distribution. 

In addition to corpus data, our evaluation of human-scale LMs includes some synthetic data generated by a frontier model, GPT-5.4.
We take steps to validate the quality of this data; these are detailed in Appendix~\ref{sec:acceptability_analysis}. Still, our results are limited in that the effect of including generated examples into the training data relative to natural examples is not fully understood, and could be confounding our results.

Finally, we note that language model training differs in important ways from human language acquisition.
As such, our results should not be taken as definitive findings about how children learn constructions.
Nevertheless, we share with other scholars (see \cref{sec:background}) the view that computational experimentation with artificial language models has a role to play in the broader scientific study of human language acquisition.

\section*{Ethical Considerations}

We do not feel the need to note any specific ethical concerns in our work. In the interest of reproducibility, our codebase is available at the following link: 


\href{https://github.com/WesScivetti/NPN_FiCT}{https://github.com/WesScivetti/NPN\_FiCT}. 

\section*{Acknowledgments}

We thank members of the NERT and PICoL labs, and anonymous ARR reviewers, for their helpful feedback. This research was supported in part by NSF award IIS-2144881. We thank the Massive Data Institute at Georgetown University for computational resources.

\bibliography{custom}

\appendix

\section{Evaluation Dataset Sizes}

Table \ref{tab:test_counts} reports the sizes of all our evaluation datasets. We limit the type frequency in Experiment 2 for our prepositions so that even infrequent NPNs like \textit{N upon N} are tested on fillers which occur several times ($n >= 3$). Entrench, $\typefreq=10$ was used to evaluate \textit{to} for Experiment 2 as it is most comparable to the datasets for the other prepositions.

\begin{table}
\centering
\small
\begin{tabular}{lcc}
\toprule
 Dataset & Filler Types & Total Tokens \\
\midrule
Entrench, $\typefreq=1$     & 1 & 40 \\
Entrench, $\typefreq=3$     & 3 & 120 \\
Entrench, $\typefreq=5$     & 5 & 200 \\
Entrench, $\typefreq=10$     & 10 & 400 \\
Entrench, $\typefreq=50$     & 50 & 2000 \\
Generalization & 50 & 2000 \\
\textit{after} & 8 & 400 \\
\textit{by} & 8 & 400 \\
\textit{upon} & 8 & 400 \\
\bottomrule
\end{tabular}
\caption{Counts of examples in each evaluation dataset. Datasets for \textit{after}, \textit{by}, and \textit{upon} are used only for Experiment 2. Entrench, $\typefreq=10$ is used for evaluating \textit{to} in Experiment 2. Given that prepositions besides \textit{to} are significantly less frequent in NPNs, we use a reduced number unique filler types for the other prepositions to ensure that evaluation fillers are seen with sufficient frequency.}
\label{tab:test_counts}
\end{table}

\section{Single-slot Accuracy Metric}\label{sec:app_accuracy}

In addition to \globaff, we define an accuracy metric which measures if a model chooses the correct filler, given the context, frame, and other fillers. 

For a given test example, we consider an example to be correct if the top predicted token was the true filler:

\begin{equation}\label{eq:acc_single}
\operatorname{Correct}
=
\mathbb{I}\!\left[\arg\max\;
P_{\lm}\!\left(\cdot \mid \frame, \context\right)
=
\filler
\right]
\end{equation}

We calculate an accuracy metric as the proportion of correct examples out of total test examples. We report these accuracy scores in \cref{sec:exp1_details} and \cref{sec:app_exp2_details}.

\section{Experiment 1 Detailed Results}
\label{sec:exp1_details}
\subsection{Single Slot Accuracy}

\begin{figure}[ht] 
\centering 
\includegraphics[width=0.95\columnwidth]{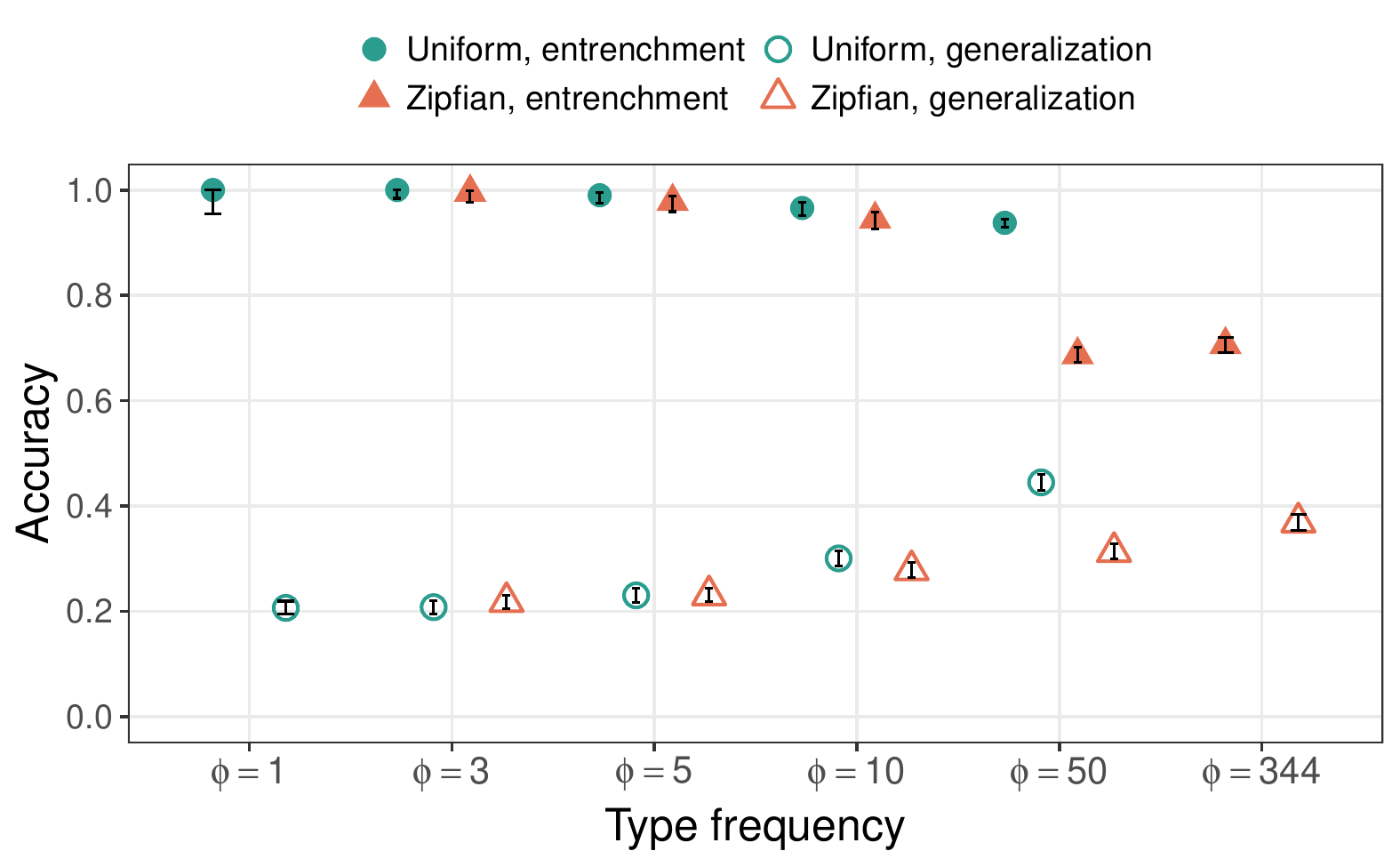}
  \caption{\textbf{Experiment 1 Accuracy Results.} Similar to \globaff, scores are high for all settings regarding entrenchment except the high \typefreq Zipfian settings. 
  For both entrenchment and generalization, uniformity outperforms Zipfianness when $\typefreq\geq10$.}
  \label{fig:exp1_acc}
\end{figure}

In \cref{fig:exp1_acc} we show the accuracy metric for Experiment 1 conditions. We see that the general trend is similar to that of \globaff. 

\subsection{Significance Testing}\label{sec:app_exp1_sig}

\paragraph{Entrenchment Results.} In \cref{tab:lme_ent_joint} and \cref{tab:lme_ent_global_affinity}, we give detailed results for the Linear Mixed Effects Model for \aff and \globaff respectively on $\test_{\texttt{seen}}$. We observe significant negative main effects of increasing \typefreq. We do not observe a consistent main effect of Zipfian distributions, but do find a consistent, negative interaction effect between $\typefreq=10$ and $\typefreq=50$ with $\zipfy=1.18$.  \cref{tab:glme_ent_accuracy} reports logistic mixed effects results for Accuracy on $\test_{\texttt{seen}}$, with results largely in line with those on our filler metrics.

\paragraph{Generalization Results.}

In \cref{tab:lme_gen_jointfiller} and \cref{tab:lme_gen_condfiller} we give detailed results for the Linear Mixed Effects Model for \aff and \globaff respectively on $\test_{\texttt{unseen}}$. Overall, we find significant effects of increasing \typefreq across both Zipfian and uniform distributions. We find no significant main effect of $z=1.18$ (Zipfian distirbutions). However, we do find that uniform distributions are facilitative for learning with $\typefreq = 10, 50$ in the form of a significant interaction effect. The effect size is more pronounced as \typefreq increases. \cref{tab:glme_gen_accuracy} reports logistic mixed effects results for Accuracy on $\test_{\texttt{unseen}}$. We similarly find main effects for larger type frequencies, and significant interaction effects for skew and type frequency at $\typefreq = 10, 50$.

\begin{table}[t]
\centering
\small\smaller
\begin{tabular}{lrrrr}
\toprule
Predictor & $\beta$ & SE & $t$ & $p$ \\
\midrule
Intercept ($\typefreq=3$, $\zipfy=0$)
    & -6.37 & 0.14 & -46.08 & $<.001$ \\

$\typefreq=5$
    & -0.78 & 0.13 & -6.12 & $<.001$ \\
$\typefreq=10$
    & -1.07 & 0.12 & -9.04 & $<.001$ \\
$\typefreq=50$
    & -1.58 & 0.11 & -13.98 & $<.001$ \\

$\zipfy=1.18$
    & -0.30 & 0.14 & -2.15 & .032 \\

$\typefreq=5 \times \zipfy=1.18$
    & 0.23 & 0.18 & 1.33 & .184 \\
$\typefreq=10 \times \zipfy=1.18$
    & -0.38 & 0.16 & -2.39 & .018 \\
$\typefreq=50 \times \zipfy=1.18$
    & -2.41 & 0.14 & -16.75 & $<.001$ \\

\midrule
\multicolumn{5}{l}{\textit{Type III omnibus tests}} \\
Type frequency
    & \multicolumn{3}{r}{$F(3,121.31)=540.51$}
    & $<.001$ \\
Skew
    & \multicolumn{3}{r}{$F(1,148.15)=367.08$}
    & $<.001$ \\
Type frequency $\times$ skew
    & \multicolumn{3}{r}{$F(3,40.61)=375.30$}
    & $<.001$ \\

\midrule
Random intercept SD (index) & \multicolumn{4}{r}{3.68} \\
Random intercept SD (model) & \multicolumn{4}{r}{0.02} \\
Residual SD & \multicolumn{4}{r}{1.85} \\

\bottomrule
\end{tabular}
\caption{
Linear mixed-effects model predicting $\aff(\lm)$ for
$\test_{\texttt{seen}}$.
Reference condition: $\typefreq=3$, $\zipfy=0$.
Random intercepts were included for evaluation example
(\texttt{index}) and model name.
}
\label{tab:lme_ent_joint}
\end{table}

\begin{table}[t]
\centering
\small\smaller
\begin{tabular}{lrrrr}
\toprule
Predictor & $\beta$ & SE & $t$ & $p$ \\
\midrule
Intercept ($\typefreq=3$, $\zipfy=0$)
    & 0.846 & 0.012 & 73.49 & $<.001$ \\

$\typefreq=5$
    & 0.010 & 0.012 & 0.78 & .434 \\
$\typefreq=10$
    & 0.004 & 0.012 & 0.32 & .752 \\
$\typefreq=50$
    & 0.005 & 0.011 & 0.46 & .646 \\

$\zipfy=1.18$
    & -0.012 & 0.013 & -0.92 & .359 \\

$\typefreq=5 \times \zipfy=1.18$
    & -0.029 & 0.017 & -1.69 & .093 \\
$\typefreq=10 \times \zipfy=1.18$
    & -0.046 & 0.016 & -2.87 & .005 \\
$\typefreq=50 \times \zipfy=1.18$
    & -0.312 & 0.015 & -21.15 & $<.001$ \\

\midrule
\multicolumn{5}{l}{\textit{Type III omnibus tests}} \\
Type frequency
    & \multicolumn{3}{r}{$F(3,86.91)=230.00$}
    & $<.001$ \\
Skew
    & \multicolumn{3}{r}{$F(1,91.01)=463.18$}
    & $<.001$ \\
Type frequency $\times$ skew
    & \multicolumn{3}{r}{$F(3,49.70)=355.62$}
    & $<.001$ \\

\midrule
Random intercept SD (index) & \multicolumn{4}{r}{0.216} \\
Random intercept SD (model) & \multicolumn{4}{r}{0.007} \\
Residual SD & \multicolumn{4}{r}{0.165} \\

\bottomrule
\end{tabular}
\caption{
Linear mixed-effects model predicting global affinity for
$\test_{\texttt{seen}}$.
Reference condition: $\typefreq=3$, $\zipfy=0$.
Random intercepts were included for evaluation example
(\texttt{index}) and model name.
}
\label{tab:lme_ent_global_affinity}
\end{table}

\begin{table}[t]
\centering
\small\smaller
\begin{tabular}{lrrrr}
\toprule
Predictor & $\beta$ & SE & $z$ & $p$ \\
\midrule
Intercept ($\typefreq=3$, $\zipfy=0$)
    & 21.09 & 1.62 & 13.03 & $<.001$ \\

$\typefreq=5$
    & -14.35 & 1.63 & -8.79 & $<.001$ \\
$\typefreq=10$
    & -15.15 & 1.62 & -9.36 & $<.001$ \\
$\typefreq=50$
    & -15.78 & 1.62 & -9.76 & $<.001$ \\

$\zipfy=1.18$
    & -14.26 & 1.60 & -8.90 & $<.001$ \\

$\typefreq=5 \times \zipfy=1.18$
    & 13.25 & 1.63 & 8.11 & $<.001$ \\
$\typefreq=10 \times \zipfy=1.18$
    & 13.41 & 1.61 & 8.33 & $<.001$ \\
$\typefreq=50 \times \zipfy=1.18$
    & 10.89 & 1.60 & 6.79 & $<.001$ \\

\midrule
Random intercept SD (index) & \multicolumn{4}{r}{2.97} \\
Random intercept SD (model) & \multicolumn{4}{r}{0.04} \\

\bottomrule
\end{tabular}
\caption{
Logistic mixed-effects model predicting noun-token accuracy for
$\test_{\texttt{seen}}$. Each evaluation item contributed a binomial
response representing the number of correctly predicted noun slots out
of two. Coefficients are reported on the log-odds scale.
Reference condition: $\typefreq=3$, $\zipfy=0$.
Random intercepts were included for evaluation example
(\texttt{index}) and model name.
}
\label{tab:glme_ent_accuracy}
\end{table}

\begin{table}[t]
\centering
\small\smaller
\begin{tabular}{lrrrr}
\toprule
Predictor & $\beta$ & SE & $t$ & $p$ \\
\midrule
Intercept ($\typefreq=3$, $\zipfy=0$)
    & -18.20 & 0.20 & -90.49 & $<.001$ \\

$\typefreq=5$
    & 0.10 & 0.23 & 0.42 & .676 \\
$\typefreq=10$
    & 1.19 & 0.23 & 5.17 & $<.001$ \\
$\typefreq=50$
    & 2.42 & 0.23 & 10.56 & $<.001$ \\

$\zipfy=1.18$
    & 0.22 & 0.23 & 0.97 & .343 \\

$\typefreq=5 \times \zipfy=1.18$
    & -0.40 & 0.32 & -1.24 & .226 \\
$\typefreq=10 \times \zipfy=1.18$
    & -0.68 & 0.32 & -2.08 & .049 \\
$\typefreq=50 \times \zipfy=1.18$
    & -1.55 & 0.32 & -4.76 & $<.001$ \\

\midrule
\multicolumn{5}{l}{\textit{Type III omnibus tests}} \\
Type frequency
    & \multicolumn{3}{r}{$F(3,23.34)=51.20$}
    & $<.001$ \\
Skew
    & \multicolumn{3}{r}{$F(1,23.34)=14.31$}
    & $<.001$ \\
Type frequency $\times$ skew
    & \multicolumn{3}{r}{$F(3,23.34)=8.15$}
    & $<.001$ \\

\midrule
Random intercept SD (index) & \multicolumn{4}{r}{5.31} \\
Random intercept SD (model) & \multicolumn{4}{r}{0.28} \\
Residual SD & \multicolumn{4}{r}{1.92} \\

\bottomrule
\end{tabular}
\caption{
Linear mixed-effects model predicting \aff for
$\test_{\texttt{unseen}}$.
Reference condition: $\typefreq=3$, $\zipfy=0$.
Random intercepts were included for evaluation example
(\texttt{index}) and model name (which differentiate models by both condition and random seed).
}
\label{tab:lme_gen_jointfiller}
\end{table}

\begin{table}[t]
\centering
\small\smaller
\begin{tabular}{lrrrr}
\toprule
Predictor & $\beta$ & SE & $t$ & $p$ \\
\midrule
Intercept ($\typefreq=3$, $\zipfy=0$)
    & 0.078 & 0.009 & 9.06 & $<.001$ \\

$\typefreq=5$
    & 0.014 & 0.011 & 1.28 & .213 \\
$\typefreq=10$
    & 0.056 & 0.011 & 5.21 & $<.001$ \\
$\typefreq=50$
    & 0.188 & 0.011 & 17.53 & $<.001$ \\

$\zipfy=1.18$
    & 0.010 & 0.011 & 0.90 & .379 \\

$\typefreq=5 \times \zipfy=1.18$
    & 0.001 & 0.015 & 0.05 & .959 \\
$\typefreq=10 \times \zipfy=1.18$
    & -0.021 & 0.015 & -1.42 & .169 \\
$\typefreq=50 \times \zipfy=1.18$
    & -0.110 & 0.015 & -7.24 & $<.001$ \\

\midrule
\multicolumn{5}{l}{\textit{Type III omnibus tests}} \\
Type frequency
    & \multicolumn{3}{r}{$F(3,23.52)=123.97$}
    & $<.001$ \\
Skew
    & \multicolumn{3}{r}{$F(1,23.52)=18.47$}
    & $<.001$ \\
Type frequency $\times$ skew
    & \multicolumn{3}{r}{$F(3,23.52)=23.97$}
    & $<.001$ \\

\midrule
Random intercept SD (index) & \multicolumn{4}{r}{0.180} \\
Random intercept SD (model) & \multicolumn{4}{r}{0.013} \\
Residual SD & \multicolumn{4}{r}{0.107} \\

\bottomrule
\end{tabular}
\caption{
Linear mixed-effects model predicting \globaff for
$\test_{\texttt{unseen}}$.
Reference condition: $\typefreq=3$, $\zipfy=0$.
Random intercepts were included for evaluation example
(\texttt{index}) and model name.
}
\label{tab:lme_gen_condfiller}
\end{table}

\begin{table}[t]
\centering
\small\smaller
\begin{tabular}{lrrrr}
\toprule
Predictor & $\beta$ & SE & $z$ & $p$ \\
\midrule
Intercept ($\typefreq=3$, $\zipfy=0$)
    & -4.24 & 0.18 & -24.25 & $<.001$ \\

$\typefreq=5$
    & 0.39 & 0.18 & 2.16 & .031 \\
$\typefreq=10$
    & 1.50 & 0.18 & 8.22 & $<.001$ \\
$\typefreq=50$
    & 3.44 & 0.18 & 18.68 & $<.001$ \\

$\zipfy=1.18$
    & 0.17 & 0.18 & 0.95 & .344 \\

$\typefreq=5 \times \zipfy=1.18$
    & -0.16 & 0.25 & -0.64 & .521 \\
$\typefreq=10 \times \zipfy=1.18$
    & -0.50 & 0.25 & -1.98 & .048 \\
$\typefreq=50 \times \zipfy=1.18$
    & -1.93 & 0.26 & -7.55 & $<.001$ \\

\midrule
Random intercept SD (index) & \multicolumn{4}{r}{4.53} \\
Random intercept SD (model) & \multicolumn{4}{r}{0.22} \\

\bottomrule
\end{tabular}
\caption{
Logistic mixed-effects model predicting noun-token accuracy for
$\test_{\texttt{unseen}}$. Each evaluation item contributed a binomial
response representing the number of correctly predicted noun slots out
of two. Coefficients are reported on the log-odds scale.
Reference condition: $\typefreq=3$, $\zipfy=0$.
Random intercepts were included for evaluation example
(\texttt{index}) and model name.
}
\label{tab:glme_gen_accuracy}
\end{table}






\subsection{Per-Filler Generalization Analysis}

One possibility is that higher performance comes on fillers that are highly similar to seen fillers, which are better learned in the uniform setting. 

We break performance down by individual filler, ordered by their maximum similarity to a filler seen in training, according to 300 dimension static GloVe embeddings \citep{pennington-etal-2014-glove}. Results are in Figure \ref{fig:exp1_gen_sim} (in the main body of the paper). We see that our $\typefreq=50, \zipfy=1.18$ and $\typefreq=50, \zipfy=0$ models both show inconsistent performance across noun types, and similarity does not cleanly map onto generalization difficulty. Overall, it seems that greater performance of $\typefreq=50, \zipfy=0$ is not driven by divergences in what fillers are processed correctly, but rather by higher scores across most fillers. 

\begin{figure*}
    \centering\includegraphics[width=.97\textwidth]{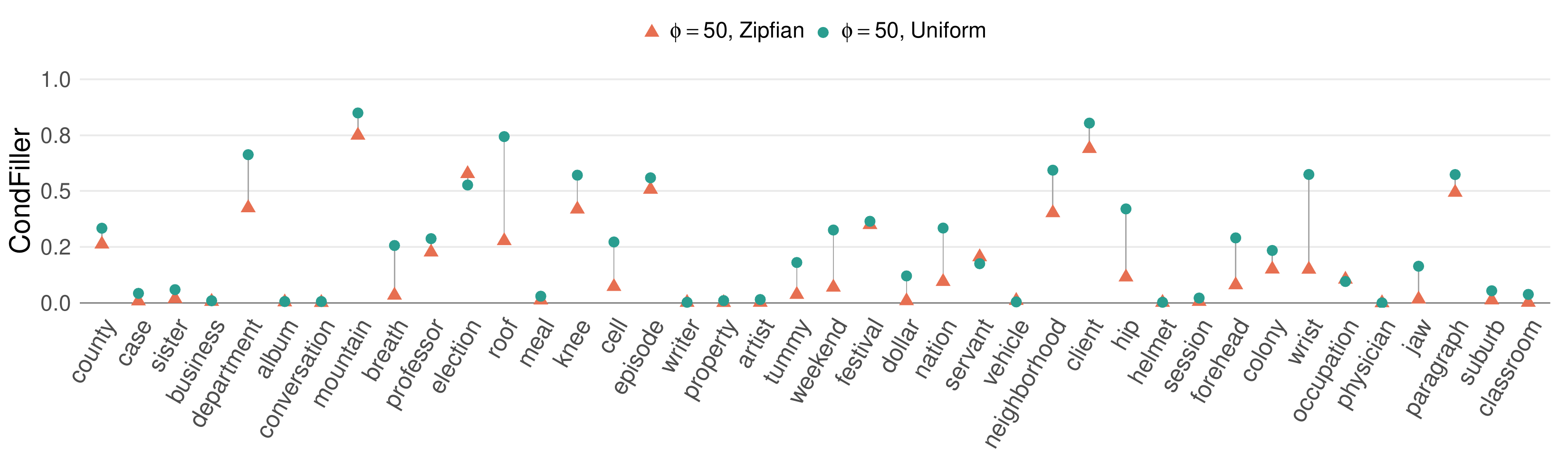}
    \caption{\textbf{\globaff scores for individual unseen fillers (generalization) from Experiment 1.} Fillers are shown in descending order by lexical frequency in BabyLM train.}
    \label{fig:exp1_gen_lexfreq}
\end{figure*}

We also order results by the underlying frequency of the filler in the BabyLM train data, independent of NPN constructions, shown in \cref{fig:exp1_gen_lexfreq}. We do not observe a clear relationship between lexical frequency and generalization performance.


\subsection{Individual Seed Results}

In \cref{tab:exp1_seed_results}, we report individual seed results for random seeds in experiment 1, for all metrics. 

\begin{table*}
\centering\small\smaller
\renewcommand{\arraystretch}{1.35}
\setlength{\tabcolsep}{3pt}
\resizebox{\textwidth}{!}{%
\begin{tabular}{llcccccccc}
\toprule
& & & \multicolumn{3}{c}{\textbf{Entrenchment}} &
\multicolumn{3}{c}{\textbf{Generalization}} \\
\cmidrule(lr){4-6}\cmidrule(lr){7-9}
\textbf{Type Frequency} &
\textbf{Distribution} &
\textbf{Seed} &
\textbf{Accuracy} &
\textbf{CondFiller} &
\textbf{JointFiller} &
\textbf{Accuracy} &
\textbf{CondFiller} &
\textbf{JointFiller} \\
\midrule
1 & Uniform & 1 & $1.000^{+0.000}_{-0.046}$ & $1.000^{+0.000}_{-0.000}$ & $-1.208^{+0.410}_{-0.410}$ & $0.217^{+0.013}_{-0.012}$ & $0.087^{+0.007}_{-0.007}$ & $-18.510^{+0.246}_{-0.246}$ \\
1 & Uniform & 2 & $1.000^{+0.000}_{-0.046}$ & $1.000^{+0.000}_{-0.000}$ & $-0.876^{+0.273}_{-0.273}$ & $0.194^{+0.013}_{-0.012}$ & $0.074^{+0.007}_{-0.007}$ & $-18.660^{+0.242}_{-0.242}$ \\
1 & Uniform & 3 & $1.000^{+0.000}_{-0.046}$ & $0.999^{+0.000}_{-0.000}$ & $-0.952^{+0.370}_{-0.370}$ & $0.208^{+0.013}_{-0.012}$ & $0.067^{+0.006}_{-0.006}$ & $-18.416^{+0.245}_{-0.245}$ \\
\midrule
3 & Uniform & 1 & $1.000^{+0.000}_{-0.016}$ & $0.991^{+0.003}_{-0.003}$ & $-4.709^{+0.454}_{-0.454}$ & $0.227^{+0.013}_{-0.013}$ & $0.093^{+0.008}_{-0.008}$ & $-18.044^{+0.243}_{-0.243}$ \\
3 & Uniform & 2 & $1.000^{+0.000}_{-0.016}$ & $0.991^{+0.003}_{-0.003}$ & $-4.661^{+0.446}_{-0.446}$ & $0.200^{+0.013}_{-0.012}$ & $0.068^{+0.006}_{-0.006}$ & $-18.425^{+0.240}_{-0.240}$ \\
3 & Uniform & 3 & $1.000^{+0.000}_{-0.016}$ & $0.991^{+0.003}_{-0.003}$ & $-5.204^{+0.434}_{-0.434}$ & $0.197^{+0.013}_{-0.012}$ & $0.073^{+0.006}_{-0.006}$ & $-18.129^{+0.241}_{-0.241}$ \\
\midrule
3 & Zipfian & 1 & $1.000^{+0.000}_{-0.016}$ & $0.985^{+0.008}_{-0.008}$ & $-5.138^{+0.609}_{-0.609}$ & $0.256^{+0.014}_{-0.013}$ & $0.104^{+0.007}_{-0.007}$ & $-17.059^{+0.229}_{-0.229}$ \\
3 & Zipfian & 2 & $0.996^{+0.003}_{-0.019}$ & $0.977^{+0.010}_{-0.010}$ & $-5.314^{+0.604}_{-0.604}$ & $0.186^{+0.012}_{-0.012}$ & $0.070^{+0.007}_{-0.007}$ & $-18.578^{+0.243}_{-0.243}$ \\
3 & Zipfian & 3 & $0.992^{+0.006}_{-0.022}$ & $0.974^{+0.012}_{-0.012}$ & $-5.015^{+0.592}_{-0.592}$ & $0.211^{+0.013}_{-0.012}$ & $0.088^{+0.007}_{-0.007}$ & $-18.296^{+0.240}_{-0.240}$ \\
\midrule
5 & Uniform & 1 & $0.993^{+0.005}_{-0.014}$ & $0.965^{+0.011}_{-0.011}$ & $-5.581^{+0.390}_{-0.390}$ & $0.225^{+0.013}_{-0.013}$ & $0.091^{+0.007}_{-0.007}$ & $-18.153^{+0.260}_{-0.260}$ \\
5 & Uniform & 2 & $0.985^{+0.008}_{-0.017}$ & $0.960^{+0.014}_{-0.014}$ & $-6.110^{+0.360}_{-0.360}$ & $0.227^{+0.013}_{-0.013}$ & $0.089^{+0.007}_{-0.007}$ & $-18.302^{+0.248}_{-0.248}$ \\
5 & Uniform & 3 & $0.993^{+0.005}_{-0.014}$ & $0.966^{+0.011}_{-0.011}$ & $-5.711^{+0.375}_{-0.375}$ & $0.239^{+0.013}_{-0.013}$ & $0.094^{+0.007}_{-0.007}$ & $-17.853^{+0.244}_{-0.244}$ \\
\midrule
5 & Zipfian & 1 & $0.973^{+0.012}_{-0.021}$ & $0.919^{+0.021}_{-0.021}$ & $-5.831^{+0.491}_{-0.491}$ & $0.221^{+0.013}_{-0.013}$ & $0.094^{+0.008}_{-0.008}$ & $-18.461^{+0.250}_{-0.250}$ \\
5 & Zipfian & 2 & $0.983^{+0.009}_{-0.018}$ & $0.926^{+0.020}_{-0.020}$ & $-5.873^{+0.500}_{-0.500}$ & $0.244^{+0.014}_{-0.013}$ & $0.113^{+0.009}_{-0.009}$ & $-18.417^{+0.254}_{-0.254}$ \\
5 & Zipfian & 3 & $0.980^{+0.010}_{-0.019}$ & $0.922^{+0.021}_{-0.021}$ & $-5.890^{+0.480}_{-0.480}$ & $0.227^{+0.013}_{-0.013}$ & $0.099^{+0.008}_{-0.008}$ & $-17.973^{+0.252}_{-0.252}$ \\
\midrule
10 & Uniform & 1 & $0.963^{+0.011}_{-0.016}$ & $0.914^{+0.016}_{-0.016}$ & $-6.443^{+0.283}_{-0.283}$ & $0.290^{+0.014}_{-0.014}$ & $0.117^{+0.008}_{-0.008}$ & $-17.022^{+0.249}_{-0.249}$ \\
10 & Uniform & 2 & $0.971^{+0.010}_{-0.014}$ & $0.909^{+0.016}_{-0.016}$ & $-6.238^{+0.300}_{-0.300}$ & $0.295^{+0.014}_{-0.014}$ & $0.138^{+0.010}_{-0.010}$ & $-17.059^{+0.255}_{-0.255}$ \\
10 & Uniform & 3 & $0.964^{+0.011}_{-0.015}$ & $0.904^{+0.016}_{-0.016}$ & $-6.499^{+0.297}_{-0.297}$ & $0.316^{+0.015}_{-0.014}$ & $0.146^{+0.009}_{-0.009}$ & $-16.959^{+0.248}_{-0.248}$ \\
\midrule
10 & Zipfian & 1 & $0.953^{+0.013}_{-0.017}$ & $0.857^{+0.020}_{-0.020}$ & $-7.151^{+0.314}_{-0.314}$ & $0.283^{+0.014}_{-0.014}$ & $0.123^{+0.009}_{-0.009}$ & $-17.473^{+0.245}_{-0.245}$ \\
10 & Zipfian & 2 & $0.945^{+0.014}_{-0.018}$ & $0.864^{+0.021}_{-0.021}$ & $-7.178^{+0.313}_{-0.313}$ & $0.288^{+0.014}_{-0.014}$ & $0.126^{+0.009}_{-0.009}$ & $-17.414^{+0.244}_{-0.244}$ \\
10 & Zipfian & 3 & $0.936^{+0.015}_{-0.019}$ & $0.833^{+0.023}_{-0.023}$ & $-6.882^{+0.339}_{-0.339}$ & $0.263^{+0.014}_{-0.013}$ & $0.117^{+0.009}_{-0.009}$ & $-17.514^{+0.247}_{-0.247}$ \\
\midrule
50 & Uniform & 1 & $0.943^{+0.007}_{-0.008}$ & $0.861^{+0.009}_{-0.009}$ & $-7.949^{+0.156}_{-0.156}$ & $0.440^{+0.015}_{-0.015}$ & $0.283^{+0.014}_{-0.014}$ & $-15.964^{+0.266}_{-0.266}$ \\
50 & Uniform & 2 & $0.942^{+0.007}_{-0.008}$ & $0.848^{+0.009}_{-0.009}$ & $-8.000^{+0.146}_{-0.146}$ & $0.435^{+0.015}_{-0.015}$ & $0.231^{+0.012}_{-0.012}$ & $-15.877^{+0.244}_{-0.244}$ \\
50 & Uniform & 3 & $0.928^{+0.008}_{-0.009}$ & $0.844^{+0.010}_{-0.010}$ & $-7.889^{+0.162}_{-0.162}$ & $0.459^{+0.015}_{-0.015}$ & $0.283^{+0.014}_{-0.014}$ & $-15.487^{+0.243}_{-0.243}$ \\
\midrule
50 & Zipfian & 1 & $0.672^{+0.015}_{-0.015}$ & $0.524^{+0.016}_{-0.016}$ & $-10.658^{+0.222}_{-0.222}$ & $0.326^{+0.015}_{-0.014}$ & $0.177^{+0.011}_{-0.011}$ & $-17.162^{+0.261}_{-0.261}$ \\
50 & Zipfian & 2 & $0.688^{+0.014}_{-0.015}$ & $0.516^{+0.016}_{-0.016}$ & $-10.668^{+0.217}_{-0.217}$ & $0.284^{+0.014}_{-0.014}$ & $0.147^{+0.011}_{-0.011}$ & $-17.227^{+0.248}_{-0.248}$ \\
50 & Zipfian & 3 & $0.701^{+0.014}_{-0.015}$ & $0.541^{+0.016}_{-0.016}$ & $-10.621^{+0.218}_{-0.218}$ & $0.329^{+0.015}_{-0.014}$ & $0.172^{+0.011}_{-0.011}$ & $-16.911^{+0.255}_{-0.255}$ \\
\midrule
344 & Zipfian & 1 & $0.702^{+0.014}_{-0.015}$ & $0.555^{+0.016}_{-0.016}$ & $-10.474^{+0.211}_{-0.211}$ & $0.377^{+0.015}_{-0.015}$ & $0.242^{+0.014}_{-0.014}$ & $-16.642^{+0.276}_{-0.276}$ \\
344 & Zipfian & 2 & $0.706^{+0.014}_{-0.015}$ & $0.565^{+0.016}_{-0.016}$ & $-10.378^{+0.232}_{-0.232}$ & $0.352^{+0.015}_{-0.015}$ & $0.235^{+0.014}_{-0.014}$ & $-16.607^{+0.266}_{-0.266}$ \\
344 & Zipfian & 3 & $0.711^{+0.014}_{-0.014}$ & $0.562^{+0.016}_{-0.016}$ & $-10.432^{+0.228}_{-0.228}$ & $0.378^{+0.015}_{-0.015}$ & $0.238^{+0.014}_{-0.014}$ & $-16.610^{+0.272}_{-0.272}$ \\
\bottomrule
\end{tabular}%
}
\caption{Individual-seed results for Experiment 1. Accuracy is noun-token accuracy. Superscripts and subscripts report the upper and lower offsets of the item-level 95\% confidence interval, respectively.}
\label{tab:exp1_seed_results}
\end{table*}

\begin{table*}
\centering
\small

\begin{tabular}{lcccc}
\toprule
Comparison & to & after & by & upon \\
\midrule

Direct + Indirect vs.\ Only Direct &
$.027$ (*) &
$1.0$ (ns) &
$.002$ (**) &
$8.60 \times 10^{-93}$ (***) \\

Only Indirect vs.\ None &
$3.01 \times 10^{-16}$ (***) &
$1.10 \times 10^{-74}$ (***) &
$1.31 \times 10^{-105}$ (***) &
$6.46 \times 10^{-101}$ (***) \\

\bottomrule
\end{tabular}

\caption{Paired t-test comparisons of \aff between model conditions by preposition. Significance codes: \textit{***} $p < .001$, \textit{ns} = not significant. Direct + Indirect is the Random filtering baseline. Only Direct means training and testing was done on NPNs with the same P. Only indirect means that testing was done on NPNs with a different P than was seen in training. None means no exposure to NPNs on any variety. Reported p-values are Bonferroni corrected for multiple comparisons.}
\label{tab:exp2_ttest}
\end{table*}

\begin{table*}
\centering\small
\begin{tabular}{lcccc}
\toprule
Comparison & after & by & to & upon \\
\midrule

Direct + Indirect vs.\ Only Direct &
$1.57 \times 10^{-13}$ (***) &
$1.34 \times 10^{-87}$ (***) &
$7.00 \times 10^{-177}$ (***) & 
$1.79 \times 10^{-183}$ (***)
 \\

Only Indirect vs.\ None &
$3.85 \times 10^{-34}$ (***) &
$4.78 \times 10^{-52}$ (***) &
$8.88 \times 10^{-124}$ (***) &
$6.95\times 10^{-44}$ (***) \\

\bottomrule
\end{tabular}

\caption{Paired t-test comparisons of \globaff between model conditions by preposition in Experiment 2. Reported p-values are Bonferroni corrected for multiple comparisons.}
\label{tab:exp2_ttest_gaff}
\end{table*}

\section{Experiment 2 Detailed Results}
\label{sec:app_exp2_details}

\cref{tab:exp2_counts} shows the counts of each NPN in the BabyLM training data, and how many were filtered for each Experiment 2 setting.

\begin{table}
\centering
\small
\begin{tabular}{lcc}
\toprule
 & Filtered Sentences & Remaining NPNs \\
\midrule
Random       & 6749 & $\approx$6749 \\
NoNPNs       & 6749 & 0 \\[5pt]
NoNafterN    & 1377 & 5372 \\
NoNbyN       & \hphantom{0}958 & 5791 \\
NoNtoN       & 3744 & 3005 \\
NoNuponN     & \hphantom{0}133 & 6616 \\[5pt]
OnlyNafterN  & 5372 & 1377 \\
OnlyNbyN     & 5791 & \hphantom{0}958 \\
OnlyNtoN     & 3005 & 3744 \\
OnlyNuponN   & 6616 & \hphantom{0}133 \\
\bottomrule
\end{tabular}
\caption{Counts of removed NPNs for all settings in Experiment 2. The total NPN count of 6749 includes prepositions investigated as well as other less productive constructions (e.g.~NPNs with \textit{over} occur 71 times). Remaining NPNs is approximate for the random setting, as NPNs could in theory be filtered by random.\finalversion{Consider moving this to the main text}}
\label{tab:exp2_counts}
\end{table}

\begin{table}
\centering\small\smaller
\begin{tabular}{lcc}
\hline
\textbf{Setting} & \textbf{\# Natural} & \textbf{\# Generated} \\
\hline
Natural & 3744 & 0\\
$\typefreq=1$ & 736 & 3008 \\
$\typefreq=3$, $\zipfy=0$ & 1546 & 2198 \\
$\typefreq=3$, $\zipfy=1.18$ & 1546 & 2198  \\
$\typefreq=5$, $\zipfy=0$ & 1858 & 1886 \\
$\typefreq=5$, $\zipfy=1.18$ & 1858 & 1886 \\
$\typefreq=10$, $\zipfy=0$ & 1749 & 1995 \\
$\typefreq=10$, $\zipfy=1.18$ & 2200 & 1544 \\
$\typefreq=50$, $\zipfy=0$ & 1554 & 2190 \\
$\typefreq=50$, $\zipfy=1.18$ & 2977 & 767 \\
\hline
\end{tabular}
\caption{Counts of generated vs natural examples in training by Experiment 1 Condition. All Experiment 1 conditions have 3744 total NPN examples in training. All Experiment 2 conditions use fully natural examples in training.}
\label{tab:gen_counts}
\end{table}

\subsection{Single-slot Accuracy}

\begin{figure*}
    \centering
    \includegraphics[width=.9\textwidth]{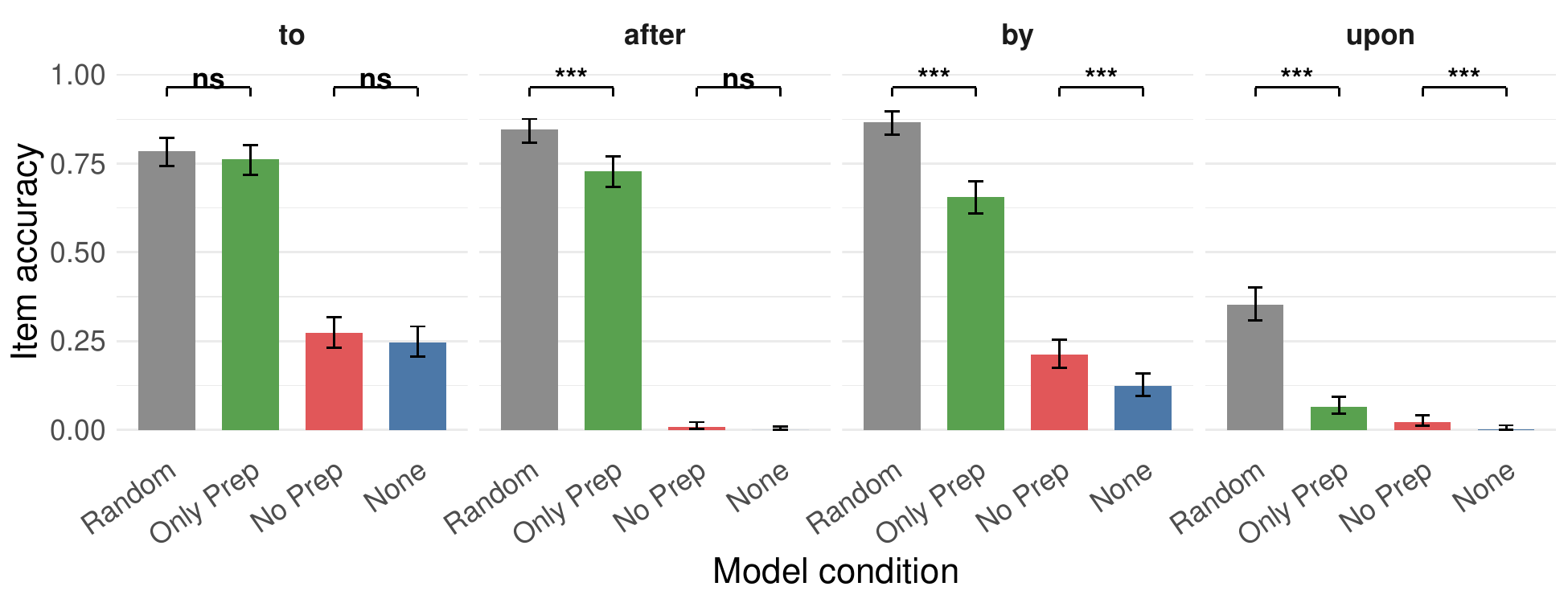}
    \caption{\textbf{Accuracy across NPN constructions.} Results are presented for 4~target constructions: N\textit{after}N, N\textit{by}N, N\textit{to}N, and N\textit{upon}N. Training condition labels indicate which NPN instances are retained after filtering---``None'': no NPNs seen in training; ``No Prep'': only NPNs with prepositions different from the target are seen; ``Only Prep'': only NPNs with the same preposition as the target; ``Random'': random filtering control with full range of NPN instances. Error bars reflect 95\% confidence intervals of the mean proportion of correct examples.}
    \label{fig:exp2_main}
\end{figure*}

Figure \ref{fig:exp2_main} shows the results for single-slot accuracy. Generally, similar trends are shown as on \globaff, but some comparisons are no longer significant for the more frequent \textit{N to N} and \textit{N after N}.

\begin{table}
\centering\small
\begin{tabular}{lc}
\toprule
\textbf{Hyperparameter} & \textbf{Value} \\
\midrule
Optimizer & AdamW \\
Learning Rate & $3\times10^{-4}$ \\
Batch Size & 256 \\
Weight Decay & 0.01 \\
Warmup Steps & 3,600 \\
Cooldown Steps & 6,000 \\
Max Sequence Length & 128 \\
Gradient Clipping & 1.0 \\
Training Steps & 60,000 \\
Adam $\beta_1$ & 0.9 \\
Adam $\beta_2$ & 0.98 \\
Adam $\epsilon$ & $1\times10^{-8}$ \\
Causal Percentage & 50\% \\
Total Model Parameters & 120M \\
\bottomrule
\end{tabular}
\caption{Pretraining hyperparameters for all models. All models were trained equally in Causal and MLM settings (Causal Percentage = 50\%).}
\label{tab:pretraining_hparams}
\end{table}

\subsection{Statistical Testing}
Here we provide more detailed results for Experiment 2, focusing on the role of indirect evidence. For NPNs with each preposition, we perform a series of paired t-tests. We perform t-tests for \globaff and \aff, contrasting the following conditions: No NPNs vs.~only indirect evidence and only direct evidence vs.~both direct and indirect evidence. We also perform an exact McNemar's test \citep{mcnemar1947sampling} for comparing single-slot accuracies, across the same paired conditions. We consider each evaluation example as a data point, and average metrics across our three random seeds for each data point. We perform a Bonferroni correction \citep{bonferroni1936teoria} for multiple comparisons and report the corrected significance values. Results are shown in \cref{tab:exp2_ttest}, \cref{tab:exp2_ttest_gaff} and \cref{tab:exp2_ttest_acc}.

\begin{table}[htbp]
\centering\small\smaller
\begin{tabular}{llrr}
\hline
\textbf{Prep} & \textbf{Comparison (CondFiller)} &
\textbf{Raw $p$} & \textbf{Adjusted $p$} \\
\hline
After & Random vs.\ Only Prep & $.037$  & $.296$ \\
After & No Prep vs.\ None     & $.017$  & $.136$ \\
By    & Random vs.\ Only Prep & $.002$  & $.016^{*}$ \\
By    & No Prep vs.\ None     & $.0007$ & $.0056^{**}$ \\
To    & Random vs.\ Only Prep & $.058$  & $.464$ \\
To    & No Prep vs.\ None     & $.033$  & $.264$ \\
Upon  & Random vs.\ Only Prep & $.0004$ & $.0032^{**}$ \\
Upon  & No Prep vs.\ None     & $.051$  & $.408$ \\
\hline
\multicolumn{4}{l}{Bonferroni correction across eight comparisons.} \\
\multicolumn{4}{l}{
  $^{*}p_{\mathrm{adj}} < .05$, $^{**}p_{\mathrm{adj}} < .01$,
  $^{***}p_{\mathrm{adj}} < .001$.} \\
\end{tabular}
\caption{Statistical Testing Across Seeds for Experiment 2.}
\label{tab:across_seeds_exp2}
\end{table}

\begin{table*}
\centering\small
\begin{tabular}{lcccc}
\toprule
Comparison & to & after & by & upon \\
\midrule

Direct + Indirect vs.\ Only Direct &
$.359$ (ns) &
$4.19 \times 10^{-17}$ (***) &
$8.18 \times 10^{-53}$ (***) &
$1.22 \times 10^{-86}$ (***) \\

Only Indirect vs.\ None &
$.270$ (ns) &
$.094$ (ns) &
$1.18 \times 10^{-30}$ (***) &
$1.93 \times 10^{-5}$ (***) \\

\bottomrule
\end{tabular}

\caption{Exact McNemar test comparisons of single-slot accuracy between model conditions by preposition in Experiment 2. Reported p-values are Bonferroni corrected for multiple comparisons.}
\label{tab:exp2_ttest_acc}
\end{table*}

\begin{table*}
\centering\small
\begin{tabular}{lccc}
\hline
\textbf{Dataset} & \textbf{Human Likert Score} & \textbf{Claude Likert Score} & \textbf{MAE} \\
\hline
Supplemental Training & 4.56 & 4.52 & .44 \\
Exp1: Entrench & 4.64 & 4.72 & .26 \\
Exp1: Generalize & 4.8 & 4.15 & .72 \\
Exp2: After & 4.87 & 4.98 & .13  \\
Exp2: By & 4.86 & 4.97 & .15 \\
Exp2: Upon & 4.78 & 4.96  & .17 \\
\hline
\end{tabular}
\caption{Summary of LM Generated Data Annotations. MAE is the Mean Absolute Error between the two raters. MAE reveals high average agreement between the human and LLM.}
\label{tab:accept_scores}
\end{table*}

\subsection{Individual Seed Results}

Here, we present results for single-slot accuracy, \globaff, and \aff by individual random seed. Intervals represent 95\% confidence intervals around the mean value for that seed. Results are reported in Table \ref{tab:exp2_seed_results}. We observe relative stability across random seeds in each condition, though there is some inter-seed variation. 

\begin{table*}
\centering
\small\smaller
\renewcommand{\arraystretch}{1.3}
\begin{tabular}{lccccc}
\hline
\textbf{Preposition} & \textbf{Model} & \textbf{Seed} & \textbf{Accuracy} & \textbf{\globaff} & \textbf{\aff} \\
\hline
To & Random & 1 & $0.880_{-0.024}^{+0.021}$ & $0.796_{-0.026}^{+0.026}$ & $-8.074_{-0.332}^{+0.332}$ \\
To & Random & 2 & $0.848_{-0.027}^{+0.023}$ & $0.760_{-0.029}^{+0.029}$ & $-8.294_{-0.359}^{+0.359}$ \\
To & Random & 3 & $0.879_{-0.024}^{+0.021}$ & $0.778_{-0.028}^{+0.028}$ & $-8.265_{-0.345}^{+0.345}$ \\
\midrule
To & Only Prep & 1 & $0.863_{-0.026}^{+0.022}$ & $0.738_{-0.029}^{+0.029}$ & $-8.280_{-0.351}^{+0.351}$ \\
To & Only Prep & 2 & $0.864_{-0.026}^{+0.022}$ & $0.750_{-0.027}^{+0.027}$ & $-7.787_{-0.374}^{+0.374}$ \\
To & Only Prep & 3 & $0.848_{-0.027}^{+0.023}$ & $0.755_{-0.029}^{+0.029}$ & $-8.158_{-0.354}^{+0.354}$ \\
\midrule
To & No Prep & 1 & $0.479_{-0.034}^{+0.035}$ & $0.277_{-0.022}^{+0.022}$ & $-11.454_{-0.410}^{+0.410}$ \\
To & No Prep & 2 & $0.486_{-0.034}^{+0.035}$ & $0.305_{-0.028}^{+0.028}$ & $-11.719_{-0.425}^{+0.425}$ \\
To & No Prep & 3 & $0.501_{-0.035}^{+0.035}$ & $0.291_{-0.025}^{+0.025}$ & $-11.672_{-0.370}^{+0.370}$ \\
\midrule
To & None & 1 & $0.434_{-0.034}^{+0.035}$ & $0.256_{-0.024}^{+0.024}$ & $-12.219_{-0.420}^{+0.420}$ \\
To & None & 2 & $0.430_{-0.034}^{+0.035}$ & $0.209_{-0.022}^{+0.022}$ & $-12.164_{-0.431}^{+0.431}$ \\
To & None & 3 & $0.456_{-0.034}^{+0.035}$ & $0.248_{-0.024}^{+0.024}$ & $-11.907_{-0.418}^{+0.418}$ \\
\midrule
After & Random & 1 & $0.863_{-0.026}^{+0.022}$ & $0.738_{-0.022}^{+0.022}$ & $-8.055_{-0.229}^{+0.229}$ \\
After & Random & 2 & $0.978_{-0.013}^{+0.008}$ & $0.841_{-0.015}^{+0.015}$ & $-7.883_{-0.210}^{+0.210}$ \\
After & Random & 3 & $0.912_{-0.022}^{+0.018}$ & $0.725_{-0.020}^{+0.020}$ & $-8.385_{-0.224}^{+0.224}$ \\
\midrule
After & Only Prep & 1 & $0.869_{-0.025}^{+0.022}$ & $0.648_{-0.022}^{+0.022}$ & $-8.382_{-0.253}^{+0.253}$ \\
After & Only Prep & 2 & $0.861_{-0.026}^{+0.022}$ & $0.658_{-0.022}^{+0.022}$ & $-8.227_{-0.222}^{+0.222}$ \\
After & Only Prep & 3 & $0.815_{-0.028}^{+0.025}$ & $0.660_{-0.021}^{+0.021}$ & $-7.814_{-0.251}^{+0.251}$ \\
\midrule
After & No Prep & 1 & $0.104_{-0.019}^{+0.023}$ & $0.064_{-0.011}^{+0.011}$ & $-13.673_{-0.287}^{+0.287}$ \\
After & No Prep & 2 & $0.105_{-0.019}^{+0.023}$ & $0.054_{-0.009}^{+0.009}$ & $-13.730_{-0.281}^{+0.281}$ \\
After & No Prep & 3 & $0.035_{-0.011}^{+0.015}$ & $0.029_{-0.006}^{+0.006}$ & $-14.180_{-0.324}^{+0.324}$ \\
\midrule
After & None & 1 & $0.011_{-0.005}^{+0.010}$ & $0.007_{-0.002}^{+0.002}$ & $-15.327_{-0.285}^{+0.285}$ \\
After & None & 2 & $0.001_{-0.001}^{+0.006}$ & $0.006_{-0.002}^{+0.002}$ & $-15.289_{-0.313}^{+0.313}$ \\
After & None & 3 & $0.020_{-0.008}^{+0.012}$ & $0.011_{-0.003}^{+0.003}$ & $-15.130_{-0.331}^{+0.331}$ \\
\midrule
By & Random & 1 & $0.927_{-0.020}^{+0.016}$ & $0.816_{-0.019}^{+0.019}$ & $-9.310_{-0.183}^{+0.183}$ \\
By & Random & 2 & $0.935_{-0.019}^{+0.015}$ & $0.810_{-0.021}^{+0.021}$ & $-9.927_{-0.204}^{+0.204}$ \\
By & Random & 3 & $0.938_{-0.019}^{+0.015}$ & $0.831_{-0.018}^{+0.018}$ & $-9.535_{-0.186}^{+0.186}$ \\
\midrule
By & Only Prep & 1 & $0.781_{-0.030}^{+0.027}$ & $0.647_{-0.023}^{+0.023}$ & $-9.665_{-0.224}^{+0.224}$ \\
By & Only Prep & 2 & $0.874_{-0.025}^{+0.021}$ & $0.693_{-0.021}^{+0.021}$ & $-9.416_{-0.181}^{+0.181}$ \\
By & Only Prep & 3 & $0.807_{-0.029}^{+0.026}$ & $0.614_{-0.022}^{+0.022}$ & $-9.173_{-0.190}^{+0.190}$ \\
\midrule
By & No Prep & 1 & $0.370_{-0.033}^{+0.034}$ & $0.266_{-0.033}^{+0.033}$ & $-13.243_{-0.447}^{+0.447}$ \\
By & No Prep & 2 & $0.424_{-0.034}^{+0.035}$ & $0.323_{-0.031}^{+0.031}$ & $-12.438_{-0.414}^{+0.414}$ \\
By & No Prep & 3 & $0.446_{-0.034}^{+0.035}$ & $0.300_{-0.033}^{+0.033}$ & $-13.792_{-0.488}^{+0.488}$ \\
\midrule
By & None & 1 & $0.161_{-0.024}^{+0.027}$ & $0.138_{-0.030}^{+0.030}$ & $-15.548_{-0.476}^{+0.476}$ \\
By & None & 2 & $0.146_{-0.023}^{+0.026}$ & $0.134_{-0.032}^{+0.032}$ & $-15.791_{-0.479}^{+0.479}$ \\
By & None & 3 & $0.160_{-0.024}^{+0.027}$ & $0.143_{-0.032}^{+0.032}$ & $-14.865_{-0.460}^{+0.460}$ \\
\midrule
Upon & Random & 1 & $0.599_{-0.034}^{+0.033}$ & $0.395_{-0.022}^{+0.022}$ & $-10.007_{-0.239}^{+0.239}$ \\
Upon & Random & 2 & $0.640_{-0.034}^{+0.033}$ & $0.487_{-0.024}^{+0.024}$ & $-9.833_{-0.269}^{+0.269}$ \\
Upon & Random & 3 & $0.626_{-0.034}^{+0.033}$ & $0.448_{-0.022}^{+0.022}$ & $-10.497_{-0.293}^{+0.293}$ \\
\midrule
Upon & Only Prep & 1 & $0.285_{-0.030}^{+0.032}$ & $0.155_{-0.017}^{+0.017}$ & $-12.705_{-0.443}^{+0.443}$ \\
Upon & Only Prep & 2 & $0.270_{-0.030}^{+0.032}$ & $0.155_{-0.018}^{+0.018}$ & $-12.290_{-0.449}^{+0.449}$ \\
Upon & Only Prep & 3 & $0.280_{-0.030}^{+0.032}$ & $0.161_{-0.018}^{+0.018}$ & $-12.054_{-0.409}^{+0.409}$ \\
\midrule
Upon & No Prep & 1 & $0.211_{-0.027}^{+0.030}$ & $0.109_{-0.014}^{+0.014}$ & $-13.120_{-0.372}^{+0.372}$ \\
Upon & No Prep & 2 & $0.134_{-0.022}^{+0.025}$ & $0.053_{-0.009}^{+0.009}$ & $-14.506_{-0.371}^{+0.371}$ \\
Upon & No Prep & 3 & $0.225_{-0.028}^{+0.030}$ & $0.102_{-0.014}^{+0.014}$ & $-13.244_{-0.339}^{+0.339}$ \\
\midrule
Upon & None & 1 & $0.106_{-0.020}^{+0.023}$ & $0.047_{-0.008}^{+0.008}$ & $-14.985_{-0.397}^{+0.397}$ \\
Upon & None & 2 & $0.085_{-0.017}^{+0.021}$ & $0.028_{-0.006}^{+0.006}$ & $-16.193_{-0.448}^{+0.448}$ \\
Upon & None & 3 & $0.115_{-0.020}^{+0.024}$ & $0.036_{-0.007}^{+0.007}$ & $-15.910_{-0.453}^{+0.453}$ \\
\hline
\end{tabular}
\caption{Individual seed results for Experiment 2. \globaff and single-slot accuracy are averaged across the two noun slots.}
\label{tab:exp2_seed_results}
\end{table*}

\subsection{Statistical Testing Across Random Seeds}

With only three random seeds, we lack statistical power to conduct robust statistical testing with means across random seeds as data points. Still, we conduct paired t-tests with each random seed as a data points, with the results shown in Table \ref{tab:across_seeds_exp2}.

When Bonferroni correction is applied, only three results remain significant: Random vs.\ Only Prep for \textit{by} and \textit{Upon}, and No Prep vs.\ None for \textit{upon}. These significant findings underscore support our conclusion that NPNs with the less frequent prepositions \textit{by} and \textit{upon} benefit more from indirect evidence. We expect that more comparisons would be significant with a larger sample of random seeds.

\section{Analysis of LM Generated NPNs}
\label{sec:acceptability_analysis}
\subsection{Generation and Acceptability Validation}
\nss{I would like to see some example sentences to illustrate high vs. low ratings}
We leverage generated examples of NPNs in order to create our filtered training sets and for evaluation. One of the authors manually annotated a subset of all generated examples for acceptability on a Likert scale (1=completely unacceptable, 5=completely acceptable). The annotator annotated 100 instances per evaluation file, and 100 instances of injected training data. In addition to a single human annotator, we leverage the LLM-as-judge paradigm \citep{Zheng_Chiang_2023} and use Claude-Sonnet-4.6 \citep{claude_sonnet46_2026} as a second annotator. We report mean Likert scores, as well as the Mean Absolute Error (MAE) between the annotators, in Table \ref{tab:accept_scores}. Overall, we observe that both human and LLM raters give high acceptability scores to generated NPNs across all settings. We report our generation prompt in Figure \ref{app:prompt_example_gen}, and our acceptability judge prompt in Figure \ref{app:prompt_example_judge}. We do not experiment with any prompt tuning as we were satisfied with the quality of the generated data. To get an idea of the naturalness of synthetic examples relative to corpus data, we provide two GPT-5.4 generated examples alongside COCA examples with the same noun for comparison.

\ex. \label{ex1} \textit{Her grandmother's stories revealed the day to day challenges of immigrant life.} (GPT-5.4)

\ex. \label{ex2} \textit{The two leaders appeared shoulder to shoulder at the press conference.} (GPT-5.4)

\ex. \label{ex3} \textit{It's less easy to live the day to day of living on a bare bones budget and getting stuck almost each and every payday with some sort of disaster.} (COCA)

\ex. \label{ex4} \textit{They were packing us in shoulder to shoulder and telling us to cover our mouths when we coughed.} (COCA)

\begin{figure}
\small
\begin{Verbatim}[breaklines, breakanywhere]
You are a linguistics data generator.

Your task is to generate {n_examples} natural, grammatical English sentences
containing the exact Noun-Preposition-Noun construction ``{npn_construction}''.

Requirements:
1. Each example must contain the exact string ``{npn_construction''.
2. Make the sentences as natural and grammatical sounding as possible.
3. Use the construction in a natural context.
4. Vary syntax and semantic context across examples.
5. Each example should be a complete sentence.
6. Output only the example sentences.
7. Keep sentences between 8 and 25 words unless naturally longer.
8. Do not generate definitions, explanations, or commentary—output only the example sentences.

Example Sentence: {example_sentence}

Output:
\end{Verbatim}
\caption{Prompt used with GPT-5.4 for generating NPNs.}
\label{app:prompt_example_gen}
\end{figure}

\begin{figure}
\small
\begin{Verbatim}[breaklines, breakanywhere]
Rate the grammatical acceptability of the sentence below on a 1–5 scale.

1 = completely unacceptable / ungrammatical
2 = mostly unacceptable
3 = marginal or awkward
4 = mostly acceptable
5 = fully acceptable / natural

Return only one integer from 1 to 5.

Sentence:
{sentence}
\end{Verbatim}
\caption{Prompt used with Claude-Sonnet-4.6 for acceptability judging.}
\label{app:prompt_example_judge}
\end{figure}



\subsection{Counts of Generated and Natural Examples by Condition}

In Table \ref{tab:gen_counts}, we report the number of generated and natural examples per experimental condition.

\section{Training Details and Hyperparameters}
\label{sec:app_training_hyper}

We train GPT-BERT \citep{charpentier-samuel-2024-bert} models from scratch for 20 epochs using the author's implementation with some minor modifications due to compute constraints. GPT-BERT optimizes both causal language modeling and masked language modeling training objectives; we train on 10 epochs for each objective. We train most models on a 47gb MIG slice of a single H100 GPU. Each model trained for roughly 10 hours. Because we train 48 total models, this amounts to roughly 480 total GPU hours. Hyperparameters are reported in Table \ref{tab:pretraining_hparams}. We reduced the batch size and max sequence length relative to the original GPT-BERT implementation due to compute constraints. We use AdamW as our optimizer as it is more appropriate for our batch size. See \citet{charpentier-samuel-2024-bert} for a complete architectural description of GPT-BERT.

The cost of generating examples using GPT-5.4 was roughly \$7. The cost of running Claude-Sonnet-4.6 for acceptability judgments was less than \$1.

\section{Use of Scientific Artifacts}
\label{sec:append_art}

We use several existing artifacts. We use GPT-5.4 \citep{openai_gpt54_2026} and Claude-Sonnet-4.6 \citep{claude_sonnet46_2026}, both of which are licensed for academic use, and our use was within their intended use cases. We also used freely available academic code for GPT-BERT \citep{charpentier-samuel-2024-bert}, which was also used as intended.

\section{Disclosure of AI Use}
\label{sec:append_ai}

During the research process, one author used an AI coding plugin while writing scripts to batch evaluation of multiple models, and while drafting code to generate visualizations. All code was verified by the author for accuracy. 

We also used AI in order to provide first drafts of some latex tables, which were manually checked and verified.

\end{document}